\documentclass[letterpaper]{article} 
\usepackage[ccby]{aaai2027} 
\usepackage[hyphens]{url} 
\usepackage{graphicx} 
\usepackage{natbib} 
\usepackage{caption} 
\usepackage{kotex}
\usepackage{algorithm}
\usepackage{algpseudocode}
\usepackage{booktabs}
\usepackage{amsmath}
\usepackage{amssymb}
\usepackage{amsthm}
\usepackage{multirow}
\newtheorem{theorem}{Theorem}

\newcommand{\sci}[2]{#1\mathrm{e}{#2}}
\newcommand{\res}[2]{{\ensuremath{#1 \pm #2}}}
\newcommand{\bestres}[2]{{\ensuremath{\boldsymbol{#1 \pm #2}}}}
\newcommand{\secondres}[2]{{\ensuremath{\underline{#1 \pm #2}}}}

\title{VP-PINNs: Variable-Projection Physics-Informed Neural Networks for Inverse Problems}
\author{Jaeseung Kim\equalcontrib, Dongyeon Lee\equalcontrib, Hwijae Son\corresponding}
\affiliations{Department of Mathematics, Konkuk University, Seoul, Republic of Korea\\
\{dgd05037, dylee0801, hwijaeson\}@konkuk.ac.kr}

\begin{document}

\maketitle

\begin{abstract}
Physics-informed neural networks (PINNs) typically solve PDE inverse problems by jointly optimizing neural representations of the solution and an unknown physical quantity. This coupling allows errors in the two variables to compensate for one another, so a small training loss need not imply accurate inverse recovery. We propose VP-PINNs, a variable-projection framework that represents the target function in a fixed basis and computes its coefficients at each iteration through an exact regularized least-squares or nonnegative least-squares solve. The linear inverse variables are thereby eliminated, leaving only the state-network parameters in the nonlinear optimization. Across four inverse PDE benchmarks, VP-PINNs achieve the lowest target-function errors and the best alignment between low training loss and accurate recovery. The full paper, including the appendix, and code are available at \url{https://github.com/HwijaeSon/VP-PINNs}.
\end{abstract}


\section{Introduction} \label{sec:Introduction}

Inverse problems governed by partial differential equations (PDEs) seek to
recover unknown parameters, coefficients, source terms, or constitutive
relations from sparse and potentially noisy observations
\cite{vogel2002computational,kaipio2005statistical}. Physics-informed neural
networks (PINNs) provide a natural framework for such problems by representing
the state variable with a neural network and incorporating the governing
equations, boundary conditions, and available measurements into a
differentiable objective
\cite{raissi2019physics,karniadakis2021physics,cuomo2022scientific}. The
original PINN formulation demonstrated that unknown physical quantities could
be inferred jointly with the state-network parameters, and subsequent studies
have extended this paradigm to increasingly complex inverse settings
\cite{yang2021b}. \citet{tartakovsky2020physics} identified
spatially varying hydraulic conductivity and unknown constitutive relations
in subsurface flows, while \citet{lu2021physics} introduced
hard-constrained PINNs for PDE-constrained inverse design. PINN-based
inversion has also been applied to experimental and stochastic systems; for
example, \citet{son2024pinn} inferred governing parameters of noisy
thermoacoustic oscillations by combining a Fokker--Planck model with
observational data. More recently, neural-operator methods
\cite{molinaro2023neural,cho2025physics} and diffusion-based approaches
\cite{huang2024diffusionpde} have emerged as complementary paradigms for PDE
inversion. Among these approaches, inverse PINNs remain attractive because
they incorporate the governing physics directly, typically without requiring
paired state--inverse training data.

Despite this flexibility, PINN training is often difficult. The objective
typically combines multiple loss terms with different scales, derivative
orders, and convergence rates, which can lead to gradient imbalance,
numerical stiffness, and highly ill-conditioned loss landscapes
\cite{wang2021understanding,krishnapriyan2021characterizing,
rathore2024challenges}. A variety of techniques have therefore been developed
to improve PINN optimization, including adaptive loss weighting
\cite{mcclenny2022self,son2023enhanced}, residual-based adaptive sampling
\cite{wu2023comprehensive}, modified network architectures
\cite{wang2021understanding}, and curvature-aware optimization methods
\cite{rathore2024challenges}. These developments improve different aspects of
the composite physics-informed objective, but they do not directly address
the additional interaction between the state and the unknown quantity in
inverse problems.

Inverse PINNs introduce a distinct source of difficulty because the
state-network parameters and the unknown physical quantity are optimized
simultaneously. An inaccurate state approximation can be compensated for by
an inaccurate inverse estimate, and vice versa, while still producing a small
PDE residual. Consequently, training may converge slowly or unstably, or
produce a small composite loss despite an inaccurate recovered quantity. This
state--inverse coupling also weakens the relationship between training loss
and inverse-recovery accuracy, making the loss value alone an unreliable
indicator of whether the unknown physical quantity has been identified
correctly.

A natural way to separate the state and inverse variables is to formulate the inverse problem as a bilevel optimization problem. In this formulation, the lower-level problem estimates the state for a fixed value of the unknown quantity by minimizing the physics-informed state objective. The upper-level problem then updates the unknown quantity so that the resulting state agrees with the available observations. Recent bilevel PINN methods explicitly impose this nested structure and compute the upper-level gradient through implicit differentiation, repeated lower-level optimization, or a learned approximation of the local solution operator~\cite{hao2022bi,zhang2026bilo}. Although this viewpoint provides a principled separation between state estimation and inverse recovery, its implementation can be computationally demanding because the lower-level neural state problem must be repeatedly solved or differentiated through.

Variable projection offers an alternative when one of the variables enters the problem \textit{linearly}. It is a classical technique
for separable nonlinear least-squares problems that computes the conditional
optimum of the linear variables and eliminates them from the nonlinear search
\cite{golub1973differentiation,o2013variable}. In neural PDE solvers, variable
projection has mainly been used to eliminate linear output-layer coefficients
in forward problems~\cite{dong2022numerical}. Dong and
Wang extended this idea to inverse parametric PDEs
through reciprocal formulations that eliminate either the inverse parameters
or the output-layer coefficients of random-weight neural networks~\cite{dong2023method}.
These formulations, however, rely on fixed hidden features and optimize the
remaining parameter block through nonlinear least squares, making their
integration with fully trainable PINNs and spatially varying, potentially
constrained target functions less direct.

We adopt a different separation of the state and target variables. The state
is represented by a fully trainable neural network, whereas only the target
function is expanded in a prescribed set of fixed basis functions, $f_{\mathbf c}(x)=\sum_{k=1}^{q}c_k\phi_k(x), \mathbf c=(c_1,\ldots,c_q)^\top\in\mathbb R^q$ 
with unknown coefficient vector $\mathbf c$. In many inverse problems, this representation makes the PDE
residual affine in $\mathbf c$ for a fixed state. The coefficient subproblem
conditioned on the current state network therefore becomes a regularized
linear least-squares problem~\cite{lawson1995solving}, or a nonnegative
least-squares (NNLS) problem when nonnegativity is imposed.

Based on this formulation, we propose \textbf{VP-PINNs}, a
variable-projection framework for physics-informed PDE inverse problems. Each
training iteration consists of an exact coefficient solve followed by a
single Adam update of the state-network parameters using the exact profile
gradient. Unlike bilevel approaches, VP-PINNs require neither repeated
lower-level neural-network optimization nor general-purpose hypergradient
computation. We establish the equivalence of the joint and reduced
formulations at the level of global minimizers and derive the exact profile
gradient of the reduced objective. Across four inverse PDE benchmarks,
VP-PINNs consistently achieve the lowest target-function errors among the
compared methods. Our main contributions are as follows:

\begin{itemize}
\item We propose VP-PINNs, which eliminate the linear inverse coefficients
through exact regularized least-squares or NNLS solves while retaining a
fully trainable state network.

\item We show that the reduced formulation preserves the global minimizers
of the joint problem and that its gradient can be computed with the optimal
coefficients held fixed.

\item Across four inverse PDE benchmarks, VP-PINNs achieve the lowest mean
target-function errors, while the results show that training loss alone is
not a reliable indicator of inverse-recovery accuracy.

\end{itemize}
 

\section{Problem Setup}
\label{sec:problem_setup}

We consider inverse problems governed by a PDE on a domain
$\Omega \subset \mathbb{R}^d$ with boundary $\partial\Omega$:
\begin{equation}
\mathcal{P}[u,f](x)=0
\quad \text{in } \Omega,
\qquad
\mathcal{B}u(x)=g(x)
\quad \text{on } \partial\Omega,\nonumber
\end{equation}
where $\mathcal{P}$ denotes the PDE operator, $\mathcal{B}$ the boundary
operator, $u$ the state variable, and $f$ the unknown target function to be
recovered. Depending on the problem, $f$ may represent a source term or a
spatially varying coefficient. 

The available measurements are represented through an observation operator
$\mathcal{O}$:
\begin{equation}
y^{\mathrm{obs}}
=
\mathcal{O}u+\varepsilon,\nonumber
\end{equation}
where $y^{\mathrm{obs}}\in\mathbb{R}^{N_{\mathrm{obs}}}$ denotes the observed
data and $\varepsilon$ represents measurement noise. The operator
$\mathcal{O}$ may describe pointwise measurements, boundary measurements,
local averages, or other partial observations of the state.

In a conventional inverse PINN, the state and the target function are
approximated by two neural networks, $u_\theta$ and $f_\eta$, whose parameters
are optimized jointly. The physics-informed objective is assembled from
residual terms evaluated at sampled collocation points:
\begin{align}
\mathcal{L}_{\mathrm{pde}}(\theta,\eta)
&=
\frac{1}{N_r}
\sum_{i=1}^{N_r}
\left\|
\mathcal{P}[u_\theta,f_\eta](x_i^r)
\right\|^2,\nonumber
\\
\mathcal{L}_{\mathrm{obs}}(\theta)
&=
\frac{1}{N_{\mathrm{obs}}}
\left\|
\mathcal{O}u_\theta-y^{\mathrm{obs}}
\right\|_2^2,\nonumber
\\
\mathcal{L}_{\mathrm{bc}}(\theta)
&=
\frac{1}{N_b}
\sum_{i=1}^{N_b}
\left\|
\mathcal{B}u_\theta(x_i^b)-g(x_i^b)
\right\|^2.\nonumber
\end{align}
For time-dependent problems, an initial-condition loss
$\mathcal{L}_{\mathrm{ic}}(\theta)$ is included analogously.

A conventional inverse PINN minimizes a weighted sum of these terms:
\begin{equation}
\min_{\theta,\eta}\;
\lambda_{\mathrm{pde}}
\mathcal{L}_{\mathrm{pde}}(\theta,\eta)
+
\lambda_{\mathrm{obs}}
\mathcal{L}_{\mathrm{obs}}(\theta)
+
\lambda_{\mathrm{bc}}
\mathcal{L}_{\mathrm{bc}}(\theta),
\label{eq:joint_pinn}
\end{equation}
with an additional initial-condition term when required. This joint
optimization is challenging because the state and target function estimates are
strongly coupled. An inaccurate state approximation may be compensated for by
an inaccurate estimate of $f$ while maintaining a small PDE residual. The variable-projection
formulation addresses this coupling by representing $f$ over
fixed basis functions and analytically eliminating its linear coefficients
from the nonlinear optimization.
 
\section{Variable-Projection PINNs} \label{sec:method}

\subsection{Linear representation of the target function}
Following a standard finite-dimensional parameterization used in computational inverse problems~\cite{vogel2002computational,hansen2010discrete}, we represent the unknown target function using a prescribed set of basis
functions:
\begin{equation}
f_{\mathbf c}(x)
=
\sum_{k=1}^{q}c_k\phi_k(x)
=
\boldsymbol{\phi}(x)^\top\mathbf c,
\qquad
\mathbf c\in\mathbb R^q,
\label{eq:basis_expansion}
\end{equation}
where the basis functions $\{\phi_k\}_{k=1}^q$ remain fixed throughout
training. The basis may consist of Fourier functions, B-splines, radial basis functions, or other problem-dependent dictionaries. The basis functions are summarized in the Appendix. 

We assume that, for a fixed state $u_\theta$, the PDE residual is affine in
$\mathbf c$. Evaluating it at the collocation points
$\mathcal X_r=\{x_i^r\}_{i=1}^{N_r}$ gives $\mathbf r_{\mathrm{pde}}(\theta,\mathbf c)
=
\mathbf d(\theta)-\mathbf A(\theta)\mathbf c,$ where $\mathbf d(\theta)\in\mathbb R^{N_r}$ is independent of $\mathbf c$ and
$\mathbf A(\theta)\in\mathbb R^{N_r\times q}$ contains the contributions of
the fixed basis functions.

For instance, an inverse-source problem
$\mathcal P[u,f]=\mathcal Lu-f$ converts to
\[
d_i(\theta)=\mathcal Lu_\theta(x_i^r),
\qquad
A_{ik}=\phi_k(x_i^r),
\]
and for the Darcy flow inverse problem,
$\mathcal P[u,f]=-\nabla\cdot(f\nabla u)-s$, each column of
$\mathbf A(\theta)$ is obtained by evaluating
$\nabla\cdot(\phi_k\nabla u_\theta)$ at the collocation points.
Thus, $\mathbf A$ may depend on the state network, but the PDE residual
remains affine in $\mathbf c$.

\subsection{Reduced physics-informed objective}

We collect all loss terms that depend only on the state network into
\begin{equation}
F(\theta)
=
\lambda_{\mathrm{obs}}\mathcal L_{\mathrm{obs}}(\theta)
+
\lambda_{\mathrm{bc}}\mathcal L_{\mathrm{bc}}(\theta)
+
\lambda_{\mathrm{ic}}\mathcal L_{\mathrm{ic}}(\theta),\nonumber
\end{equation}
where the initial-condition term is omitted for stationary problems. The joint
objective is
\begin{equation}
\mathcal J(\theta,\mathbf c)
=
F(\theta)
+
\frac{1}{2}
\left\|
\mathbf d(\theta)-\mathbf A(\theta)\mathbf c
\right\|_{\mathbf W}^{2}
+
\frac{\alpha}{2}
\left\|\mathbf c\right\|_2^2,
\label{eq:joint_objective}
\end{equation}
where $\|\mathbf v\|_{\mathbf W}^2=\mathbf v^\top\mathbf W\mathbf v$,
$\mathbf W\succ0$ contains collocation weights, and
$\frac{\alpha}{2}\|\mathbf c\|_2^2$ is an optional regularizer.

For fixed $\theta$, the coefficient subproblem is quadratic. Define
\begin{equation}
\mathbf Q(\theta)
=
\mathbf A(\theta)^\top\mathbf W\mathbf A(\theta)
+
\alpha\mathbf I,
\qquad
\mathbf b(\theta)
=
\mathbf A(\theta)^\top\mathbf W\mathbf d(\theta).\nonumber
\end{equation}
Assuming $\mathbf Q(\theta)\succ0$, its unique minimizer is determined by
\begin{equation}
\mathbf Q(\theta)\mathbf c^\star(\theta)
=
\mathbf b(\theta).
\label{eq:c_star}
\end{equation}
VP-PINNs eliminate the coefficient vector and optimize the reduced objective
\begin{align}
\overline{\mathcal J}(\theta)
={}&
\mathcal J\bigl(\theta,\mathbf c^\star(\theta)\bigr)
\nonumber\\
={}&
F(\theta)
+
\frac{1}{2}
\left\|
\mathbf d(\theta)
-
\mathbf A(\theta)\mathbf c^\star(\theta)
\right\|_{\mathbf W}^{2}
+
\frac{\alpha}{2}
\left\|
\mathbf c^\star(\theta)
\right\|_2^2.
\label{eq:profile_objective}
\end{align}
For a coefficient minimizer \(\mathbf c^\star(\theta)\), the first-order
optimality condition implies
\begin{equation}
\nabla_\theta \overline{\mathcal J}(\theta)
=
\left.
\nabla_\theta \mathcal J(\theta,\mathbf c)
\right|_{\mathbf c=\mathbf c^\star(\theta)}.
\label{eq:profile_gradient}
\end{equation}
Therefore, the derivative of the coefficient solution map
\(\mathbf c^\star(\theta)\) is not required when computing the reduced gradient.
The coefficient vector is treated as fixed, while gradients are propagated
through the current evaluations of \(\mathbf A(\theta)\) and
\(\mathbf d(\theta)\). Consequently, nonlinear optimization is performed only over the state-network parameters $\theta$. 

\subsection{Nonnegative basis functions and NNLS}
\label{subsec:nnls}

In many inverse problems, the target function represents a physical quantity
that must remain nonnegative. To impose this constraint while preserving the
linear representation in \eqref{eq:basis_expansion}, we choose basis functions
satisfying
\begin{equation}
\phi_k(x)\geq 0,
\qquad
x\in\Omega,
\quad
k=1,\ldots,q,\nonumber
\end{equation}
and constrain the coefficients by
\(\mathbf c\geq\mathbf 0\). It then follows directly that
\[
f_{\mathbf c}(x)
=
\sum_{k=1}^{q}c_k\phi_k(x)
\geq 0
\qquad
\text{for all }x\in\Omega.
\]
Nonnegative basis functions such as B-splines and radial basis functions are
therefore suitable when the sign of the target function is known in advance.

Under this constraint, the coefficient update is given by the weighted,
regularized nonnegative least-squares problem
\begin{equation}
\mathbf c^\star(\theta)
=
\operatorname*{arg\,min}_{\mathbf c\geq\mathbf 0}
\left\{
\frac{1}{2}
\left\|
\mathbf d(\theta)-\mathbf A(\theta)\mathbf c
\right\|_{\mathbf W}^{2}
+
\frac{\alpha}{2}
\left\|\mathbf c\right\|_2^2
\right\}.
\label{eq:nnls}
\end{equation}
Thus, \eqref{eq:c_star} is used for unconstrained target functions, whereas
\eqref{eq:nnls} replaces it when nonnegativity is physically required. The
reduced objective \eqref{eq:profile_objective} remains unchanged, with
\(\mathbf c^\star(\theta)\) denoting the corresponding constrained minimizer.

The NNLS solution should not be obtained by solving the unconstrained system
and clipping its negative entries. Such clipping generally fails to minimize
\eqref{eq:nnls} because the coefficients are coupled through
\(\mathbf A(\theta)\) and \(\mathbf W\). Instead, the
nonnegativity constraint is enforced directly during the coefficient solve.

To characterize the constrained solution, define
\begin{equation}
\mathbf g^\star
=
\mathbf A(\theta)^\top\mathbf W
\left(
\mathbf A(\theta)\mathbf c^\star(\theta)
-
\mathbf d(\theta)
\right)
+
\alpha 
\mathbf c^\star(\theta).\nonumber
\end{equation}
The Karush--Kuhn--Tucker conditions for \eqref{eq:nnls} are
\begin{equation}
\mathbf c^\star(\theta)\geq\mathbf 0,
\qquad
\mathbf g^\star\geq\mathbf 0,
\qquad
c_k^\star(\theta)g_k^\star=0,
\quad
k=1,\ldots,q.
\label{eq:nnls_kkt}
\end{equation}
Consequently, a positive coefficient satisfies the corresponding stationary
equation, whereas a coefficient associated with an inactive basis function
remains at zero.

Under the assumption \(\mathbf Q(\theta)\succ0\), the objective in
\eqref{eq:nnls} is strictly convex and the NNLS minimizer is unique. Although the active set may change as \(\theta\) is updated, Danskin's theorem
gives the same profile-gradient identity as in
\eqref{eq:profile_gradient} whenever the NNLS minimizer is unique and the reduced
objective is differentiable~\cite{danskin1967theory}. Thus, the gradient with respect to \(\theta\) is computed while holding
\(\mathbf c^\star(\theta)\) fixed, without differentiating through the NNLS solver.

\subsection{Implementation}
At each training iteration, VP-PINNs first compute the
conditionally optimal coefficient vector
$\mathbf c^\star(\theta)$ using either the regularized linear
solve in~\eqref{eq:c_star} or the NNLS solve in~\eqref{eq:nnls}. The resulting
coefficient vector is detached from the computational graph
and held fixed while one Adam update is applied to the
state-network parameters. The coefficient vector is then
recomputed using the updated state network before the next
Adam step. Thus, every state-network update uses the exact
profile gradient in~\eqref{eq:profile_gradient}. Algorithm~\ref{alg:vp_pinn} summarizes the training procedure. Final evaluation uses the stored state
and coefficients from the last update.

\begin{algorithm}[t]
\caption{Training of VP-PINNs}
\label{alg:vp_pinn}
\begin{algorithmic}[1]
\Require Initial state-network parameters $\theta^{(0)}$
\Require Number of training iterations $N_{\mathrm{iter}}$

\For{$n=0,\ldots,N_{\mathrm{iter}}-1$}
    \State Evaluate $\mathbf A(\theta^{(n)})$ and
    $\mathbf d(\theta^{(n)})$

    \If{the target function is constrained to be nonnegative}
        \State Compute $\mathbf c^{(n)}$ by solving
        the NNLS problem~\eqref{eq:nnls}
    \Else
        \State Construct $\mathbf Q(\theta^{(n)})$ and
        $\mathbf b(\theta^{(n)})$
        \State Solve
        $\mathbf Q(\theta^{(n)})\mathbf c^{(n)}
        =
        \mathbf b(\theta^{(n)})$~\eqref{eq:c_star}
    \EndIf

    \State Detach $\mathbf c^{(n)}$ from the computational graph

    \State Compute
    \[
    \mathbf g^{(n)}
    \gets
    \nabla_\theta
    \mathcal J
    \left(
    \theta^{(n)},\mathbf c^{(n)}
    \right)
    \]
    \quad\text{ } with $\mathbf c^{(n)}$ held fixed

    \State Update
    \[
    \theta^{(n+1)}
    \gets
    \operatorname{AdamStep}
    \left(
    \theta^{(n)},\mathbf g^{(n)}
    \right)
    \]
\EndFor

\State \Return
$\theta^{(N_{\mathrm{iter}})}$ and
$\mathbf c^{(N_{\mathrm{iter}}-1)}$
\end{algorithmic}
\end{algorithm}

\subsection{Optimization properties}
\label{subsec:optimization_properties}

We now characterize the optimization properties of VP-PINNs. We first
consider the unconstrained coefficient subproblem, for which
\(\mathbf c^\star(\theta)\) is determined by \eqref{eq:c_star}. The result
allows \(\mathbf A(\theta)\) to depend on the state network, as in
coefficient-identification problems such as Darcy flow. The following result specializes classical variable-projection identities to the physics-informed objective considered here \cite{golub1973differentiation,golub2003separable,o2013variable}.

\begin{theorem}[Exact elimination and profile-gradient properties]
\label{thm:vp_properties}
Assume that \(\mathcal J\) in \eqref{eq:joint_objective} is continuously
differentiable and that
\begin{equation}
\mathbf Q(\theta)
=
\mathbf A(\theta)^\top\mathbf W\mathbf A(\theta)
+
\alpha\mathbf I_q
\succ 0\nonumber
\end{equation}
for every \(\theta\) in the region of interest. Let
\(\mathbf c^\star(\theta)\) be defined by \eqref{eq:c_star}, and define
\[
\overline{\mathcal J}(\theta)
=
\mathcal J\bigl(\theta,\mathbf c^\star(\theta)\bigr).
\]
Then the following properties hold.

\begin{enumerate}
\item[] \textbf{(i) Exact objective-gap identity.}
For every \((\theta,\mathbf c)\),
\begin{equation}
\mathcal J(\theta,\mathbf c)
=
\overline{\mathcal J}(\theta)
+
\frac{1}{2}
\left\|
\mathbf c-\mathbf c^\star(\theta)
\right\|_{\mathbf Q(\theta)}^2,
\label{eq:gap_identity}
\end{equation}
where
\(\|\mathbf v\|_{\mathbf Q}^2=\mathbf v^\top\mathbf Q\mathbf v\).
Consequently,
\[
\overline{\mathcal J}(\theta)
\leq
\mathcal J(\theta,\mathbf c),
\]
with equality if and only if
\(\mathbf c=\mathbf c^\star(\theta)\).

\item[] \textbf{(ii) Equivalence of global minimizers.}
\begin{equation}
\inf_{\theta,\mathbf c}\mathcal J(\theta,\mathbf c)=\inf_\theta\overline{\mathcal J}(\theta).
\nonumber
\end{equation}
Moreover, \(\theta^\star\) is a global minimizer of
\(\overline{\mathcal J}\) if and only if
\[
\bigl(\theta^\star,\mathbf c^\star(\theta^\star)\bigr)
\]
is a global minimizer of \(\mathcal J\).

\item[] \textbf{(iii) Exact profile gradient and stationary-point
correspondence.}
\begin{equation}
\nabla_\theta\overline{\mathcal J}(\theta)
=
\left.
\partial_\theta\mathcal J(\theta,\mathbf c)
\right|_{\mathbf c=\mathbf c^\star(\theta)},
\label{eq:exact_profile_gradient}
\end{equation}
where \(\partial_\theta\) denotes differentiation with respect to
\(\theta\) while holding \(\mathbf c\) fixed. Consequently,
\begin{equation}
\nabla_\theta\overline{\mathcal J}(\theta)=\mathbf 0
\quad\Longleftrightarrow\quad
\nabla_{\theta,\mathbf c}
\mathcal J
\bigl(\theta,\mathbf c^\star(\theta)\bigr)
=
\mathbf 0.\nonumber
\end{equation}
Thus, the reduced gradient can be evaluated without differentiating
through the coefficient solver. When \(\mathbf A(\theta)\) depends on the
state network, the differentiation in \eqref{eq:exact_profile_gradient}
still accounts for the dependence of both \(\mathbf A(\theta)\) and
\(\mathbf d(\theta)\) on \(\theta\).
\end{enumerate}
\end{theorem}

Theorem~\ref{thm:vp_properties} shows that exact variable projection
preserves the global solutions of the joint objective while restricting
the state-network optimization to conditionally optimal coefficients. The objective-value equivalence also holds for the NNLS formulation when
the minimization over \(\mathbf c\) is restricted to
\(\mathbb R_+^q\). When the constrained minimizer is unique, Danskin's
theorem \citep{danskin1967theory} gives the same profile-gradient identity
as in \eqref{eq:exact_profile_gradient}. At an active constraint, however,
stationarity with respect to \(\mathbf c\) is characterized by the KKT
conditions in \eqref{eq:nnls_kkt}, rather than by
\(\nabla_{\mathbf c}\mathcal J=\mathbf 0\). The exact quadratic gap
identity in \eqref{eq:gap_identity} is specific to the unconstrained
subproblem. Proofs are provided in the Appendix.

\section{Experiments} \label{sec:Experiments}

We evaluate VP-PINNs on four PDE inverse problems that cover the two structural regimes considered in our formulation. For the parabolic and elliptic inverse-source problems, the design matrix $\mathbf A$ is independent of the state network and can therefore be assembled once and reused throughout training. In contrast, for the Darcy and Fisher--KPP coefficient-identification problems, $\mathbf A(\theta)$ depends on the current state approximation and must be recomputed at each iteration, while the residual remains affine in the coefficient vector $\mathbf c$.

The benchmark suite also spans two distinct dictionary constructions.
The inverse-source problems use tensor-product spectral
bases~\cite{boyd2001chebyshev}. The parabolic sine basis enforces
$f|_{\partial\Omega}=0$ exactly, whereas the elliptic cosine basis
permits nonzero source values on the boundary. The Darcy and
Fisher--KPP problems instead employ positive partition-of-unity
RBF dictionaries with a positive floor~\cite{wendland2002fast}.
Combined with the NNLS coefficient solve, this construction
guarantees nonnegativity of the recovered physical quantity.

Throughout the VP-PINN experiments, the state is represented by a fully connected $\tanh$ network and optimized with Adam on the reduced objective \eqref{eq:profile_objective}. We report relative $L^2$ errors on a dense uniform grid, averaged over independent runs. Detailed hyperparameters, evaluation grids and additional results are
provided in the Appendix.

\subsection{Baselines} \label{sec:baselines}
We compare VP-PINNs against seven baseline configurations. The vanilla inverse PINN~\cite{raissi2019physics} jointly optimizes independent state and target networks using the weighted objective~\eqref{eq:joint_pinn}. We consider both an unweighted setting, in which all loss weights are set to one, and a weighted setting with problem-specific tuned values of $\lambda$, thereby separating the effect of loss balancing from that of coefficient elimination. The h-PINN~\cite{lu2021physics} retains the same joint optimization scheme but replaces the penalty formulation with an augmented Lagrangian on the observation term. These baselines retain the coupled optimization of the state and target function and therefore serve as the primary points of comparison for VP-PINNs.

We further include three baselines that address related but distinct aspects of inverse optimization. MultiAdam~\cite{yao2023multiadam} is a scale-invariant optimizer originally developed for forward PINNs. It balances the gradients of individual loss terms using gradient momentum, but does not remove the coupling between the state and target function. The bilevel PINN
(BPN)~\cite{hao2022bi} formulates inversion as a bilevel problem, solving a lower-level state-estimation problem and using a Broyden-based hypergradient to update the upper-level target variable. VarPro-F1~\cite{dong2023method} eliminates the inverse coefficients from a single-domain frozen random-weight state representation and optimizes the remaining output-layer coefficients through nonlinear least squares. Unlike VarPro-F1, whose hidden features remain fixed, VP-PINNs retain a fully trainable state network and recompute the conditionally optimal coefficients at every Adam iteration.

To isolate the effect of exact coefficient elimination from that of the
fixed target representation, we include a Basis-PINN baseline. It uses the
same target function representation, coefficient objective and constraints as VP-PINNs,
but updates coefficients with Adam: unconstrained updates for the
inverse-source problems and projection onto the nonnegative orthant for
Darcy and Fisher--KPP. Baseline-specific settings are provided in the Appendix.

\subsection{Parabolic Inverse-Source Problem}
 
We consider a time-dependent parabolic equation on $\Omega=[0,1]^2$ over
the interval $(0,T]$ with $T=\tfrac43$,
\begin{align}
\mathcal P[u,f]
&:=
\partial_t u-\Delta u-f(x)\,g(t)=0
&& \text{in }\Omega\times(0,T],
\nonumber\\
\mathcal B u
&:=
u=b
&& \text{on }\partial\Omega\times(0,T],
\nonumber\\
\mathcal I u
&:=
u(\cdot,0)=u_0
&& \text{in }\Omega,
\nonumber
\end{align}
where the source is separable with a known temporal profile $g(t)$ and an unknown spatial profile $f$. The inversion input is a single final-time measurement $u(x,t_1)=\varphi(x)$ at $t_1=\tfrac43$ together with the boundary and initial data~\cite{zhang2023stability}. Following the reference benchmark, we take
\begin{align}
u^\star(x,t)&=\sin(\pi t)\sin(\pi x_1)\sin(\pi x_2),
\nonumber\\
f^\star(x)&=\sin(\pi x_1)\sin(\pi x_2),
\nonumber\\
g(t)&=\pi\cos(\pi t)+2\pi^2\sin(\pi t),\nonumber
\end{align}
which satisfies the zero initial and homogeneous boundary conditions, and we sample $\varphi(x)=u^\star(x,\tfrac43)$. Since $f^\star$ vanishes on $\partial\Omega$, we expand the source over the sine-tensor dictionary $\phi_{mn}(x)=\sin(m\pi x_1)\sin(n\pi x_2)$, $1\le m,n\le M$. Every basis function vanishes on $\partial\Omega$, so $f_{\mathbf c}=0$ on $\partial\Omega$ holds exactly for every coefficient vector, and hence for every state iterate; the homogeneous boundary condition on the source is thus imposed as a hard constraint built into the dictionary rather than through a penalty term. This illustrates how structural priors on the target function are enforced directly through the choice of dictionary. Moreover, as the design matrix $\mathbf{A}$ is fixed, the coefficient solve reduces to reusing a single pre-computed factorization, and this problem isolates the effect of exact coefficient elimination. From the single final-time observation, VP-PINNs attain $\mathrm{err}_f=1.158\times10^{-2}$, the lowest mean source error among all methods (Table~\ref{tab:main}).

\begin{table*}[t]
\centering
\small
\textbf{(a) State error}\par
\begin{tabular}{@{}lcccc@{}}
\toprule
Method & Parabolic ($\mathrm{err}_{u}$) & Elliptic ($\mathrm{err}_{u}$) & Darcy ($\mathrm{err}_{u}$) & Fisher--KPP ($\mathrm{err}_{u}$) \\
\midrule
Vanilla
& \res{\sci{3.834}{-2}}{\sci{1.548}{-2}}
& \secondres{\sci{1.289}{-2}}{\sci{7.202}{-3}}
& \res{\sci{5.324}{-3}}{\sci{1.817}{-3}}
& \res{\sci{3.017}{-3}}{\sci{3.284}{-4}} \\
h-PINN
& \res{\sci{3.797}{-2}}{\sci{2.696}{-3}}
& \res{\sci{1.291}{-2}}{\sci{2.852}{-4}}
& \res{\sci{3.528}{-3}}{\sci{1.937}{-4}}
& \res{\sci{5.934}{-3}}{\sci{6.437}{-4}} \\
Vanilla ($\lambda$)
& \secondres{\sci{4.291}{-3}}{\sci{9.920}{-4}}
& \res{\sci{1.303}{-2}}{\sci{2.030}{-3}}
& \res{\sci{9.622}{-4}}{\sci{1.151}{-4}}
& \res{\sci{9.807}{-3}}{\sci{1.477}{-3}} \\
MultiAdam
& \res{\sci{1.034}{+0}}{\sci{1.424}{-2}}\,$^\dagger$
& \res{\sci{4.205}{-2}}{\sci{4.008}{-2}}
& \res{\sci{3.600}{-2}}{\sci{3.092}{-2}}
& \res{\sci{5.403}{-1}}{\sci{1.473}{-1}}\,$^\dagger$ \\
BPN
& \res{\sci{7.846}{-2}}{\sci{2.553}{-2}}
& \res{\sci{1.120}{+1}}{\sci{5.266}{+0}}\,$^\dagger$
& \res{\sci{2.091}{-3}}{\sci{1.917}{-4}}
& \res{\sci{2.504}{-1}}{\sci{2.140}{-1}} \\
VarPro-F1
& \res{\sci{7.949}{-1}}{\sci{1.404}{-2}}\,$^\dagger$
& \res{\sci{2.106}{-2}}{\sci{2.815}{-2}}
& \res{\sci{1.263}{-3}}{\sci{1.052}{-4}}
& \res{\sci{4.021}{-1}}{\sci{4.592}{-3}} \\
Basis-PINN
& \bestres{\sci{3.493}{-3}}{\sci{2.116}{-4}}
& \res{\sci{1.531}{-2}}{\sci{2.032}{-3}}
& \secondres{\sci{7.038}{-4}}{\sci{1.187}{-4}}
& \secondres{\sci{1.641}{-3}}{\sci{6.531}{-5}} \\
\midrule
VP-PINN (Ours)
& \res{\sci{5.454}{-3}}{\sci{2.274}{-3}}
& \bestres{\sci{8.600}{-3}}{\sci{4.793}{-3}}
& \bestres{\sci{9.519}{-5}}{\sci{5.796}{-5}}
& \bestres{\sci{1.510}{-3}}{\sci{4.893}{-5}} \\
\bottomrule
\end{tabular}\par
\textbf{(b) Unknown target function error}\par
\begin{tabular}{@{}lcccc@{}}
\toprule
Method & Parabolic ($\mathrm{err}_{f}$) & Elliptic ($\mathrm{err}_{f}$) & Darcy ($\mathrm{err}_{\kappa}$) & Fisher--KPP ($\mathrm{err}_{r}$) \\
\midrule
Vanilla
& \res{\sci{2.476}{-1}}{\sci{9.476}{-2}}
& \res{\sci{3.625}{-2}}{\sci{1.581}{-2}}
& \res{\sci{3.663}{-2}}{\sci{1.166}{-2}}
& \res{\sci{3.308}{-2}}{\sci{3.645}{-3}} \\
h-PINN
& \res{\sci{6.766}{-2}}{\sci{3.462}{-3}}
& \secondres{\sci{2.477}{-2}}{\sci{4.460}{-3}}
& \res{\sci{2.451}{-2}}{\sci{1.041}{-3}}
& \res{\sci{7.219}{-2}}{\sci{6.805}{-3}} \\
Vanilla ($\lambda$)
& \res{\sci{4.769}{-2}}{\sci{1.262}{-2}}
& \res{\sci{2.604}{-2}}{\sci{2.291}{-3}}
& \res{\sci{8.422}{-3}}{\sci{1.175}{-3}}
& \res{\sci{1.705}{-1}}{\sci{2.378}{-2}} \\
MultiAdam
& \res{\sci{1.000}{+0}}{\sci{5.251}{-4}}\,$^\dagger$
& \res{\sci{6.019}{-2}}{\sci{5.689}{-2}}
& \res{\sci{1.286}{-1}}{\sci{1.102}{-1}}
& \res{\sci{1.305}{+0}}{\sci{4.967}{-1}}\,$^\dagger$ \\
BPN
& \res{\sci{7.875}{-1}}{\sci{3.205}{-1}}\,$^\dagger$
& \res{\sci{2.494}{+0}}{\sci{1.372}{+0}}\,$^\dagger$
& \res{\sci{1.410}{-2}}{\sci{7.865}{-4}}
& \res{\sci{2.796}{-1}}{\sci{2.108}{-1}} \\
VarPro-F1
& \res{\sci{8.409}{-1}}{\sci{2.985}{-2}}\,$^\dagger$
& \res{\sci{4.960}{-2}}{\sci{6.397}{-2}}
& \res{\sci{1.045}{-2}}{\sci{8.455}{-4}}
& \res{\sci{3.647}{-1}}{\sci{1.639}{-2}} \\
Basis-PINN
& \secondres{\sci{1.339}{-2}}{\sci{1.384}{-3}}
& \res{\sci{3.244}{-2}}{\sci{3.711}{-3}}
& \secondres{\sci{6.742}{-3}}{\sci{1.703}{-4}}
& \secondres{\sci{4.963}{-3}}{\sci{2.269}{-4}} \\
\midrule
VP-PINN (Ours)
& \bestres{\sci{1.158}{-2}}{\sci{7.878}{-4}}
& \bestres{\sci{1.717}{-2}}{\sci{1.015}{-2}}
& \bestres{\sci{4.684}{-4}}{\sci{2.141}{-5}}
& \bestres{\sci{4.381}{-3}}{\sci{2.178}{-4}} \\
\bottomrule
\end{tabular}\par
\caption{Relative $L^2$ errors (mean $\pm$ sample SD) over three runs
for Parabolic, Elliptic, and Darcy, and ten for Fisher--KPP.
Boldface and underlining mark the lowest and second-lowest means. $\dagger$ marks
mean error $\geq0.5$, not a solver stopping criterion.}
\label{tab:main}
\end{table*}

\subsection{Elliptic Inverse-Source Problem} \label{subsec:Elliptic Inverse Source Problem}
We next consider a second-order elliptic equation on the bounded domain $\Omega=[0,1]^2\subset\mathbb R^2$ with a Neumann boundary condition, 
\begin{align}
\mathcal P[u,f] &:= -\nabla\!\cdot\!(\sigma\nabla u)+c\,u-f=0 && \text{in }\Omega,\nonumber\\
\mathcal B u &:= \sigma\,\partial_\nu u = g && \text{on }\partial\Omega,
\label{eq:elliptic}
\end{align}
where $\sigma$ is the diffusion coefficient, $c$ a known reaction term, and $\nu$ the outward normal. The coefficients $\sigma$ and $c$ are assumed to be known, while the source $f$ is unknown~\cite{zhang2023solving}. The inversion input is the state $u$ observed on an interior subregion $\Omega_s\subset\Omega$ together with the boundary data $g$; from these the source $f$ is recovered over the whole domain. Following the reference benchmark, we take the prescribed exact solution
\begin{align}
u^\star(x) &=\sin(\pi x_1)+x_2^3, \nonumber \\ 
\sigma(x) &=c(x)=e^{-30\left[(x_1-0.5)^2+(x_2-0.5)^2\right]}, \nonumber
\end{align}
from which the corresponding source $f^\star$ is obtained analytically via~\eqref{eq:elliptic}. The interior observations are sampled from $u^\star$ on $\Omega_s=[\tfrac14,\tfrac34]\times[\tfrac12,\tfrac34]$. Because the diffusion and reaction coefficients $\sigma,c$ are localized Gaussians that
decay toward $\partial\Omega$, the source $f^\star$ is concentrated in the
interior. We expand the source over the cosine-tensor dictionary
$\phi_{mn}(x)=\cos(m\pi x_1)\cos(n\pi x_2)$,
$0\le m,n<M$, with $M=48$. This dictionary permits nonzero
source values on $\partial\Omega$. Again, the design matrix
$\mathbf{A}$ is fixed during training. VP-PINNs recover the
source to $\mathrm{err}_f=1.717\times10^{-2}$, the lowest mean
source error among all methods, while MultiAdam and BPN have
substantially larger source errors (Table~\ref{tab:main}).

\subsection{Darcy Flow Permeability Estimation}
 
We then consider steady state Darcy flow on the unit square $\Omega=[0,1]^2$
with homogeneous Dirichlet boundary conditions,
\begin{align}
\mathcal P[u,\kappa]
&:=
-\nabla\!\cdot\!\bigl(\kappa(x)\nabla u(x)\bigr)-s(x)=0,
&& x\in\Omega,
\nonumber\\
\mathcal B u
&:=
u(x)=0,
&& x\in\partial\Omega, \nonumber
\end{align}
where the unknown is the permeability field $\kappa$ and the volumetric source $s$ is known~\cite{cho2025physics}. We represent the permeability over an $8\times8$ positive partition-of-unity Gaussian RBF dictionary with a floor,
\begin{equation}
\kappa_{\mathbf c}(x)
=
\kappa_{\mathrm{floor}}+\boldsymbol\phi(x)^\top\mathbf c,
\qquad
\kappa_{\mathrm{floor}}=0.5, \nonumber
\end{equation}
for which $\phi_k\ge0$ and $\sum_k\phi_k\equiv1$. We take the prescribed exact solution $u^\star(x)=\sin(\pi x_1)\sin(\pi x_2)$ and an analytic reference permeability $\kappa^\star$ outside the reconstruction basis span, from which the corresponding source $s$ is obtained analytically. The target formula is given in the Appendix. The inversion input is the noiseless state sampled at interior points, and the homogeneous Dirichlet condition is imposed as a hard constraint on the state network. Expanding $-\nabla\!\cdot\!(\kappa_{\mathbf c}\nabla u_\theta)-s$ yields a residual that is
affine in $\mathbf c$, with $\mathbf d(\theta)=-\kappa_{\mathrm{floor}}\Delta
u_\theta-s$ and columns $A_{ik}=\phi_k(x_i)\Delta u_\theta(x_i)+\nabla\phi_k(x_i)
\!\cdot\!\nabla u_\theta(x_i)$, so the design matrix depends on the state network and is recomputed at every training iteration while the residual stays affine in $\mathbf c$. Since permeability must remain positive, we enforce
$\mathbf c\ge\mathbf 0$ \emph{exactly} at every iteration through the NNLS solve~\eqref{eq:nnls}; combined with the partition-of-unity dictionary this guarantees $\kappa_{\mathbf c}\ge\kappa_{\mathrm{floor}}$ throughout $\Omega$. VP-PINNs recover both the state and the permeability with the lowest mean errors
($\mathrm{err}_u=9.519\times10^{-5}$, $\mathrm{err}_\kappa=4.684\times10^{-4}$, Table~\ref{tab:main}).

\subsection{Fisher--KPP Reaction-Rate Identification}

\begin{figure*}[t]
\centering
\includegraphics[width=\textwidth]{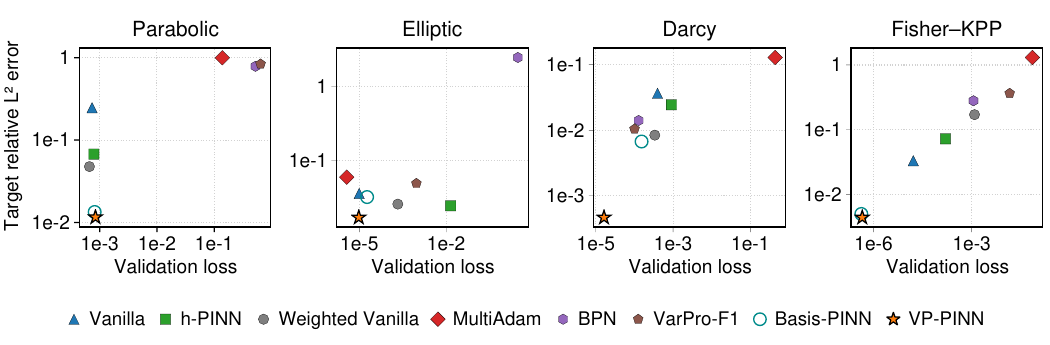}
\caption{Validation loss versus target relative $L^2$ error across four problems. VP-PINNs consistently combine low loss with accurate target recovery, while some baselines incur substantially larger recovery errors at comparable losses.}

\label{fig:benchmarks}
\end{figure*}

Finally, we consider the Fisher--KPP reaction diffusion equation on
$\Omega=[0,1]^2$ over $(0,T]$ with $T=1$ and Neumann boundary conditions,

\begin{align*}
\mathcal P[u,r]
&:= \partial_t u-D\Delta u-r(x)u(1-u)=0,
\\
&\qquad \text{in } \Omega\times(0,T],
\\
\mathcal B u
&:= \partial_\nu u=0,
\\
&\qquad \text{on } \partial\Omega\times(0,T],
\end{align*} with diffusivity $D=10^{-2}$ and an initial state $u_0$ consisting of two
Gaussian bumps. The unknown is the spatial reaction-rate field $r$, and the
inversion input is interior space--time measurements of the state~\cite{cristofol2013stable} with Gaussian noise at $1\%$ of the clean observation standard deviation. The analytic reaction-rate target is outside the reconstruction basis span; its formula and reference-state generation are given in the Appendix. We expand the reaction rate as
\begin{equation}
r_{\mathbf c}(x)
=
r_{\mathrm{floor}}+\boldsymbol\phi(x)^\top\mathbf c,
\qquad
r_{\mathrm{floor}}=0.5, \nonumber
\end{equation}
over an $8\times8$ positive partition-of-unity Gaussian RBF dictionary, for which
$\phi_k\ge0$ and $\sum_k\phi_k\equiv1$. As for Darcy, we enforce $\mathbf c\ge\mathbf 0$ exactly at each iteration through the NNLS solve~\eqref{eq:nnls}; combined with the partition-of-unity dictionary and the floor, this guarantees $r_{\mathbf c}\ge r_{\mathrm{floor}}$ throughout $\Omega$. The corresponding design entries are $A_{ik}=\phi_k(x_i)\,u_\theta(t_i,x_i)\bigl(1-u_\theta(t_i,x_i)\bigr)$; the residual is
again affine in $\mathbf c$, though $\mathbf A(\theta)$ now depends on the state network quadratically through $u_\theta(1-u_\theta)$ and is recomputed at every training iteration. VP-PINNs recover the reaction rate to $\mathrm{err}_r=4.381\times10^{-3}$, the lowest mean reaction-rate error among all methods (Table~\ref{tab:main}).

\section{Results}
Table~\ref{tab:main} reveals a consistent advantage of VP-PINNs in the primary quantity of interest for inverse problems: recovery of the unknown target. VP-PINNs attain the lowest mean target error on all four benchmarks, with the most pronounced improvement observed for Darcy flow, where the mean permeability error of $4.684\times10^{-4}$ is more than an order of magnitude smaller than that of the next best method, Basis-PINN. On the elliptic problem, VP-PINNs attain the lowest mean state and source errors, while the bilevel and gradient-balanced baselines have substantially larger source errors. Most notably, the parabolic problem exposes a distinction that is obscured by state error alone. Although the weight-tuned vanilla PINN attains a lower mean state error, its source error is more than four times larger than that of VP-PINNs. This discrepancy illustrates the state--inverse decoupling that motivates our formulation: accurate state fitting does not necessarily imply accurate recovery of the unknown target. On Fisher--KPP, VP-PINNs and Basis-PINN achieve comparable state accuracy, with mean reaction-rate errors of $4.381\times10^{-3}$ and $4.963\times10^{-3}$, respectively.

These results also clarify the distinction between VP-PINNs and the optimization-oriented baselines. MultiAdam rescales gradients across loss components but does not remove the coupling between the state and the target. BPN addresses this coupling through a bilevel formulation, but requires repeated lower-level optimization and remains less accurate on the present benchmarks. In contrast, VP-PINNs compute the conditionally optimal target function at each
iteration, rather than gradually refining its coefficients through
gradient-based optimization.

Figure~\ref{fig:benchmarks} illustrates the distinction between fitting the inverse-PINN objective and accurately recovering the unknown target. VP-PINNs consistently combine low validation loss with low target error across the four benchmarks. In particular, on parabolic and elliptic problems, competing methods attain comparable validation losses yet incur substantially larger recovery errors. These observations provide empirical evidence that VP-PINNs mitigate the small-loss/large-error failure mode.

\section{Conclusion}
We introduced VP-PINNs, a variable-projection framework for PDE inverse
problems whose target function enters the residual linearly through a
prescribed dictionary. By computing the conditionally optimal target
coefficients through an exact regularized least-squares or nonnegative
least-squares solve, VP-PINNs remove the linear inverse variables from
gradient-based training while retaining a fully trainable state network.
The reduced formulation preserves the global minimizers of the joint
objective and yields the exact profile gradient without differentiating
through the coefficient solver. It also accommodates structural priors,
boundary behavior, and nonnegativity through the dictionary and coefficient
constraints. On parabolic, elliptic, Darcy, and Fisher--KPP inverse
problems, VP-PINNs attain the lowest mean target-function error across all benchmarks. The experiments further show that a small PINN loss does not necessarily certify accurate inverse recovery, highlighting the importance of explicitly addressing state--inverse coupling. The present framework is limited to targets that admit an affine residual representation, although this class encompasses many practically significant inverse problems. Extending the framework to nonlinearly parameterized targets is a natural direction for future work.
\label{camera:main_end}

\section*{Acknowledgments}
This work was supported by National Research Foundation of Korea (NRF) grants funded by the Korean government (Ministry of Science and ICT, MSIT) (No. RS-2026-25491905 and RS-2026-25506577) and by the National Institute for Mathematical Sciences (NIMS) grant funded by the Korean Government (NIMS-S26110000).
\clearpage

\bibliography{aaai2027}
\clearpage

\newpage

\appendix
\newlength{\appmethodwidth}
\setlength{\appmethodwidth}{75pt}
\newlength{\appresultwidth}
\setlength{\appresultwidth}{\dimexpr(\textwidth-\appmethodwidth-16pt)/4\relax}
\newcommand{\appm}[1]{\makebox[\appmethodwidth][l]{#1}}
\newcommand{\appv}[1]{\makebox[\appresultwidth][c]{#1}}

\providecommand{\appnum}{\ensuremath{\mathtt{0000.000}}}

\section{Experimental Details}\label{app:experimental_details}
\subsection{Basis Functions}\label{app:basis_functions}
The basis functions and their length scales are fixed throughout
training. For the inverse-source problems, the design matrix is
precomputed on the fixed PDE collocation set. For Darcy and Fisher--KPP,
it is assembled from the current state approximation at each update.

\paragraph{Tensor-product spectral bases.}
For the parabolic problem, we take
\[
\phi_{mn}(x)=\sin(m\pi x_1)\sin(n\pi x_2),
\qquad 1\leq m,n\leq5.
\]
The $q=25$ sine modes enforce $f_{\mathbf c}=0$ on
$\partial\Omega$. The reference source is the $(m,n)=(1,1)$ mode,
so it has no finite-basis approximation error. The design entries are
$A_{i,(m,n)}=g(t_i)\phi_{mn}(x_i)$ for the separable source $f(x)g(t)$.

For the elliptic problem, we instead take
\[
\phi_{mn}(x)=\cos(m\pi x_1)\cos(n\pi x_2),
\qquad 0\leq m,n<48.
\]
The $q=2304$ modes include the constant mode and permit nonzero source
values on $\partial\Omega$. They are unnormalized and ordered
lexicographically in $(m,n)$; the coefficient regularizer includes the constant
coefficient. The reference source is computed analytically from the
prescribed state and the known coefficients in \eqref{eq:elliptic},
independently of the reconstruction dictionary.

\paragraph{Positive partition-of-unity Gaussian RBF basis.}
For Darcy and Fisher--KPP, let
\[
\xi_{ij}=\left(\frac{i}{n_x-1},\frac{j}{n_y-1}\right),
\quad 0\leq i<n_x,\quad 0\leq j<n_y,
\]
denote uniformly spaced centers on $[0,1]^2$. We define
\begin{align*}
\psi_{ij}(x)&=\exp\!\left[-\frac12\left(
\frac{(x_1-\xi_{ij,1})^2}{\sigma_x^2}
+\frac{(x_2-\xi_{ij,2})^2}{\sigma_y^2}\right)\right],\\
\phi_{ij}(x)&=\frac{\psi_{ij}(x)}{\sum_{a,b}\psi_{ab}(x)},\\
\sigma_x&=\frac{\rho}{n_x-1},\qquad \sigma_y=\frac{\rho}{n_y-1}.
\end{align*}
Here $\rho>0$ is the width scale. These functions satisfy
$\phi_{ij}(x)\geq0$ and
$\sum_{i,j}\phi_{ij}(x)=1$. We take $n_x=n_y=8$, with
$\rho=1.5$ for Darcy and $\rho=1.35$ for Fisher--KPP. The target functions are
\begin{equation}
\begin{aligned}
\kappa_{\mathbf c}(x)&=0.5+\sum_{i,j}c_{ij}\phi_{ij}(x),\\
r_{\mathbf c}(x)&=0.5+\sum_{i,j}c_{ij}\phi_{ij}(x).
\end{aligned}
\label{eq:app_positive_fields}
\end{equation}
Consequently, $\mathbf c\geq\mathbf0$ guarantees that each field is
bounded below by $0.5$ throughout the domain.

For Darcy, the divergence operator requires derivatives of the
normalized basis, which we differentiate analytically as
\[
\partial_{x_\ell}\phi_k
=\phi_k\left(\partial_{x_\ell}\log\psi_k
-\sum_j\phi_j\partial_{x_\ell}\log\psi_j\right).
\]
Thus, the design columns are
$\phi_k\Delta u_\theta+\nabla\phi_k\cdot\nabla u_\theta$,
and the coefficient-independent term is
$d_i=-0.5\Delta u_\theta(x_i)-s(x_i)$.
For Fisher--KPP, no spatial derivative of the basis is required:
\begin{align*}
A_{ik}(\theta)&=\phi_k(x_i)u_\theta(t_i,x_i)
\bigl(1-u_\theta(t_i,x_i)\bigr),\\
d_i(\theta)&=\partial_tu_\theta-D\Delta u_\theta
-0.5u_\theta(1-u_\theta),
\end{align*}
where the terms in the second line are evaluated at $(t_i,x_i)$.
These expressions give the residual $\mathbf d-\mathbf A\mathbf c$
in \eqref{eq:joint_objective}.

\subsection{Benchmark Data and Reference Solutions}\label{app:target_selection_evaluation}
We take the analytic target functions
\begin{align*}
\kappa^\star(x)={}&1.1\\
&+0.75\exp\!\left(-\frac{(x_1-0.32)^2}{0.10}
-\frac{(x_2-0.35)^2}{0.13}\right)\\
&+0.55\exp\!\left(-\frac{(x_1-0.73)^2}{0.12}
-\frac{(x_2-0.68)^2}{0.10}\right),\\
r^\star(x)={}&1.1\\
&+0.75\exp\!\left(-\frac{(x_1-0.38)^2}{0.10}
-\frac{(x_2-0.29)^2}{0.13}\right)\\
&+0.55\exp\!\left(-\frac{(x_1-0.67)^2}{0.12}
-\frac{(x_2-0.74)^2}{0.10}\right).
\end{align*}
The targets are fixed across methods and training seeds and are
defined independently of the reconstruction dictionaries. For Darcy,
we take $u^\star(x)=\sin(\pi x_1)\sin(\pi x_2)$ and compute
$s=-\kappa^\star\Delta u^\star-\nabla\kappa^\star\cdot\nabla u^\star$.

For Fisher--KPP, we solve the forward problem on a $65\times65$
spatial grid with $D=10^{-2}$ and time step $\Delta t=2\times10^{-3}$
up to $T=1$. With the mirrored finite-difference Neumann Laplacian
$L_h$, the time step is
\[
(I-\Delta t D L_h)U^{n+1}
=U^n+\Delta t\,r_h\odot U^n\odot(1-U^n),
\]
where $r_h$ is the analytic reaction rate sampled on the grid and
$\odot$ denotes componentwise multiplication. This scheme treats diffusion
implicitly and reaction explicitly. We retain 101 equally spaced snapshots,
including the initial and final states. The initial condition is
\begin{align*}
u_0(x)={}&0.035\\
&+0.26\exp\!\left(-\frac{(x_1-0.24)^2+(x_2-0.30)^2}{0.018}\right)\\
&+0.10\exp\!\left(-\frac{(x_1-0.72)^2+(x_2-0.75)^2}{0.028}\right).
\end{align*}

The shared Fisher--KPP observation set contains 1,200 space--time grid points
sampled without replacement from snapshots with $t>0$, using data
seed 1234. For the selected clean values $u_i^{\rm clean}$, we take
\begin{align*}
y_i^{\mathrm{obs}}&=u_i^{\rm clean}+\varepsilon_i,\qquad
\varepsilon_i\overset{\rm iid}{\sim}\mathcal N(0,\sigma^2),\\
\sigma&=0.01\left[\frac1{1200}\sum_i
(u_i^{\rm clean}-\overline u^{\rm clean})^2\right]^{1/2}.
\end{align*}
The shared observation locations and noise realization are fixed across
training seeds for VP-PINNs, Basis-PINN, Vanilla, Vanilla ($\lambda$),
h-PINN, MultiAdam, and VarPro-F1. Fisher--KPP BPN uses its own
observation construction.

\subsection{Training and Baseline Protocols}\label{app:experimental_setup}
Table~\ref{tab:hyperparameters} lists the multilayer perceptron (MLP)
architectures and settings for VP-PINNs and Basis-PINN. Within each pair,
the initial state-network parameters, target dictionary, collocation
sets, observations, and coefficient objective are the same. VP-PINNs
solve the coefficient subproblem conditioned on the current state network,
while Basis-PINN updates
the coefficients with Adam. The other baselines use the representations
and optimization protocols specified below.

\begin{table*}[t]
\centering
{\small
\setlength{\tabcolsep}{4pt}
\begin{tabular}{lcccc}
\toprule
Setting & Parabolic & Elliptic & Darcy & Fisher--KPP\\
\midrule
State network & 3--20--20--20--20--1 & 2--20--20--20--20--1
& 2--64--64--64--64--1 & 3--64--64--64--64--1\\
Hidden activation & $\tanh$ & $\tanh$ & $\tanh$ & $\tanh$\\
State output activation & Identity & Identity & Identity & Sigmoid\\
Dictionary & Sine-tensor & Cosine-tensor & PoU Gaussian RBF & PoU Gaussian RBF\\
Modes or centers & $5\times5$ & $48\times48$ & $8\times8$ & $8\times8$\\
PDE points & 2,048 & 4,096 & 4,096 & 4,096\\
IC points & 512 & -- & -- & 1,024\\
BC points & 1,024 & 396 & Hard constraint & 1,024\\
Observations & 2,500 final-time & 1,250 interior & 256 interior & 1,200 space--time\\
Noise SD & 0 & 0 & 0 & $1\%$ of clean SD\\
State Adam rate & $10^{-4}$ & $10^{-4}$ & $10^{-3}$ & $10^{-3}\to10^{-5}$\\
Basis coefficient rate & $10^{-4}$ & $10^{-4}$ & $10^{-3}$ & $5\times10^{-3}\to10^{-5}$\\
State-network updates & 400k & 400k & 400k & 400k\\
Coefficient solve & Regularized LS & Regularized LS & NNLS & NNLS\\
Regularization weight $\alpha$ & $10^{-6}$ & $10^{-6}$ & 0 & 0\\
Training seeds & 42--44 & 42--44 & 100--102 & 100--109\\
\bottomrule
\end{tabular}
}\par
\caption{Settings for VP-PINNs and Basis-PINN. Network dimensions
include the input and output layers; LS and PoU denote least squares
and partition of unity, respectively. Coefficient solves refer to VP-PINNs. For Darcy, the network output is multiplied by
$x_1(1-x_1)x_2(1-x_2)$. Fisher--KPP learning rates follow one cosine
decay over 400k updates. The inverse-source coefficient regularizer is
$\alpha\|\mathbf c\|_2^2/2$, with half-MSE residual terms.}
\label{tab:hyperparameters}
\end{table*}

\paragraph{Matched VP-PINNs and Basis-PINN training.}\label{app:matched_training}
For the inverse-source pairs, define $H_j=\tfrac12\mathcal L_j$,
where $\mathcal L_j$ is the MSE of the corresponding residual. The
implemented objectives are
\begin{align*}
\mathcal J_{\rm par}
&=H_{\rm pde}+50(H_{\rm obs}+H_{\rm ic}+H_{\rm bc})
+\frac{10^{-6}}2\|\mathbf c\|_2^2,\\
\mathcal J_{\rm ell}
&=H_{\rm pde}+100H_{\rm obs}+H_{\rm bc}
+\frac{10^{-6}}2\|\mathbf c\|_2^2.
\end{align*}
Thus, in \eqref{eq:joint_objective},
$\mathbf W=\mathbf I/N_r$ and $\alpha=10^{-6}$.
The elliptic boundary residual is the outward normal derivative
error. It is the physical flux residual divided pointwise by the known
positive coefficient $\sigma$. All 396 distinct boundary grid points
are retained; at corner nodes the implementation includes the two
incident edge components in the boundary direction.

The inverse-source PDE and boundary sets, together with the parabolic
initial-condition set, are sampled once from the uniform-grid pools
with a generator initialized at the training seed plus 101. The
observation sets contain all final-time points for Parabolic and all
points in the specified interior observation subregion for Elliptic.
For Darcy, the objective is
$\mathcal L_{\rm pde}+100\mathcal L_{\rm obs}$.
The homogeneous boundary condition is imposed by
\[
u_\theta(x)=x_1(1-x_1)x_2(1-x_2)\,N_\theta(x).
\]
For Fisher--KPP, the objective is
$\mathcal L_{\rm pde}+\mathcal L_{\rm obs}
+\mathcal L_{\rm ic}+\mathcal L_{\rm bc}$,
with no state-only warmup or coefficient regularization. The state
network normalizes time and space inputs to $[-1,1]$ and applies a
sigmoid output; its final bias is initialized to $-2$.
For both coefficient-identification pairs,
$\mathbf W=2\mathbf I/N_r$ and $\alpha=0$ in
\eqref{eq:joint_objective}. All listed training sets are used in full
at every update and remain fixed within each matched run.

At each training iteration, VP-PINNs solve the coefficient subproblem.
For the inverse-source problems, the fixed regularized normal matrix is
factorized once by Cholesky decomposition when possible, with a direct
linear solve used otherwise. For Darcy and Fisher--KPP, the detached
system is solved on the CPU in double precision using
\texttt{scipy.optimize.nnls}, with at most $20q$ iterations, and the
coefficients are cast back to the training precision. Exact minimization
in the theoretical results refers to the mathematical coefficient
minimizer; the implementation uses floating-point arithmetic.

Basis-PINN updates the coefficients with Adam. The updates are
unconstrained for Parabolic and Elliptic and followed by projection
onto $\mathbf c\geq\mathbf0$ for Darcy and Fisher--KPP. Coefficients are initialized to zero for the inverse-source problems
and Darcy. For Fisher--KPP, the initial coefficients are $c_k=0.5$,
giving an initial reaction rate of one. The state and coefficient
learning rates for Fisher--KPP each follow one cosine decay to $10^{-5}$
over 400k updates. As in Algorithm~\ref{alg:vp_pinn}, final evaluation
of VP-PINNs uses $\theta^{(N_{\mathrm{iter}})}$ and the stored coefficients
$\mathbf c^{(N_{\mathrm{iter}}-1)}$, without a further coefficient solve.

\paragraph{Independent target networks.}
For Parabolic, Vanilla, Vanilla ($\lambda$), and h-PINN use a
$3$--$20$--$20$--$20$--$20$--$1$ state MLP and an independent
$2$--$20$--$20$--$1$ target MLP. For Elliptic, these methods use a
$2$--$20$--$20$--$20$--$20$--$1$ state MLP and a target MLP with
input dimension two, fourteen hidden layers of width 20, and output
dimension one. For the two inverse-source problems, MultiAdam uses
the same state-network architectures but a target MLP with four hidden
layers of width 20. These state and target networks have $\tanh$
hidden activations and linear outputs.

For Darcy, Vanilla, Vanilla ($\lambda$), and h-PINN use an independent
$2$--$64$--$64$--$64$--$64$--$1$ target MLP with output
$\exp(g_\eta(x))$. Their Fisher--KPP counterparts use the same
target-network dimensions and output
$0.5+\operatorname{softplus}(g_\eta(x))$.

\paragraph{Loss weights and training schedules.}
Vanilla sets all applicable loss weights to one. Vanilla ($\lambda$) uses
observation, initial-condition, and boundary weights of 50 for Parabolic;
an observation weight of 100 for Elliptic and Darcy; and observation,
initial-condition, and boundary weights of 100 for Fisher--KPP. The
remaining applicable weights are one.

For the inverse-source problems, Vanilla, Vanilla ($\lambda$), and h-PINN
use state and target Adam learning rates of $10^{-4}$. Darcy Vanilla
and Vanilla ($\lambda$) use constant Adam rates of $10^{-3}$ for both
networks. Fisher--KPP Vanilla and Vanilla ($\lambda$) train both networks
for 400k updates, with initial state and target rates of $10^{-3}$ and
$5\times10^{-3}$, respectively, and cosine decay to $10^{-5}$.

\paragraph{h-PINN protocols.}\label{app:fisher_hpinn}
The h-PINN schedules are 40 rounds of 10k updates with $\mu_0=0.1$
and multiplier $1.2$ for Parabolic, and 20 rounds of 20k updates
with $\mu_0=1$ and multiplier $2$ for Elliptic. Darcy uses 20 rounds
of 20k updates, $\mu_0=0.1$, multiplier $1.2$, and Adam rate
$10^{-3}$ for both networks. Fisher--KPP uses 40 rounds of 10k
updates, $\mu_0=0.1$, and multiplier $1.2$.

For Darcy and Fisher--KPP, let $\mathbf e_{\rm obs}$ be the vector of predicted
state values minus observations, and let $\boldsymbol{\lambda}_{\rm obs}$ be the
corresponding dual vector, initialized at zero. The objectives are
\begin{align*}
\mathcal J_{\rm h}^{\rm Darcy}
&=\mu(\mathcal L_{\rm pde}+\mathcal L_{\rm obs})
+\frac{\boldsymbol{\lambda}_{\rm obs}^{\top}\mathbf e_{\rm obs}}{N_{\mathrm{obs}}},\\
\mathcal J_{\rm h}^{\rm Fisher}
&=\mu(\mathcal L_{\rm pde}+\mathcal L_{\rm obs})
+\mathcal L_{\rm ic}+\mathcal L_{\rm bc}\\
&\quad+\frac{\boldsymbol{\lambda}_{\rm obs}^{\top}\mathbf e_{\rm obs}}{N_{\mathrm{obs}}}.
\end{align*}
In these two protocols, at the start of each subsequent round,
\[
\boldsymbol{\lambda}_{\rm obs}\gets\boldsymbol{\lambda}_{\rm obs}
+2\mu_{\rm old}\mathbf e_{\rm obs},
\qquad \mu\gets1.2\mu_{\rm old}.
\]
The observation set remains fixed, and the dual update uses residuals
evaluated at the current state network. Fisher--KPP state and target
Adam rates start at $10^{-3}$ and $5\times10^{-3}$, respectively,
with cosine decay to $10^{-5}$.

\paragraph{BPN.}
BPN uses $5\times5$ sine modes for Parabolic, $5\times5$ cosine
modes for Elliptic, $12\times12$ PoU RBFs for Darcy, and
$8\times8$ PoU RBFs for Fisher--KPP. Each run consists of 5k
warmup state-network updates and 7,900 groups of 50 inner state-network updates,
with Broyden-based outer updates. The state Adam rates are $10^{-4}$
for the inverse-source problems and $10^{-3}$ for Darcy and Fisher--KPP.
The coefficient rates are $10^{-2}$ for Parabolic and Darcy and
$5\times10^{-2}$ for Elliptic and Fisher--KPP.

Darcy BPN projects the coefficients onto the nonnegative orthant and
uses no coefficient regularization. Fisher--KPP BPN leaves the
coefficients unconstrained and uses regularization weight $10^{-5}$; the
inverse-source outer objectives use regularization weight $10^{-6}$.
The Fisher--KPP state MLP has dimensions
$3$--$64$--$64$--$64$--$64$--$1$, $\tanh$ hidden activations,
and a linear output. It uses neither the input normalization nor the
sigmoid output of the matched Fisher--KPP pair.

\paragraph{MultiAdam.}
For the inverse-source problems, MultiAdam updates the state using three groups: PDE,
boundary plus initial condition, and observation, omitting the
initial term for Elliptic. It uses rate $10^{-4}$ and
$\beta_1=\beta_2=0.99$, while the target network is updated with
a separate Adam step at $10^{-4}$ using the PDE loss.
Darcy MultiAdam uses an $8\times8$ basis, a state rate of
$10^{-3}$, and a coefficient Adam rate of $10^{-3}$ followed by
nonnegative projection. Its two loss groups are
$\mathcal L_{\rm pde}$ and $100\mathcal L_{\rm obs}$.
Fisher--KPP MultiAdam uses an independent target network, state rate
$3\times10^{-4}$, and target Adam rate $10^{-3}$. Its three
groups are $\mathcal L_{\rm pde}$,
$10\mathcal L_{\rm ic}+\mathcal L_{\rm bc}$, and
$20\mathcal L_{\rm obs}$, with constant rates over 400k updates.


\paragraph{VarPro-F1.}
VarPro-F1 uses four frozen random-weight $\tanh$ hidden layers and a
linear state-network output. A CPU nonlinear least-squares solver
optimizes the output-layer coefficients. Hidden
widths of 20 for Parabolic and Elliptic and 64 for Darcy and
Fisher--KPP give 21 and 65 output-layer coefficients, respectively,
including the bias. The solver uses its native stopping criteria,
with at most 400k function evaluations. The Adam-based methods
instead specify their budgets in state-network updates.

The target dictionaries are $5\times5$ sine modes for Parabolic,
$48\times48$ cosine modes for Elliptic, and $8\times8$ PoU RBFs
for Darcy and Fisher--KPP. Elliptic observations are noiseless.
Darcy and Fisher--KPP use unconstrained least-squares coefficients.
For Darcy, the homogeneous Dirichlet condition is imposed as a hard
constraint on the state-network output, as defined above.
For Fisher--KPP, inputs are normalized to $[-1,1]$ and the state-network
output is linear. The objective assigns weight 100 to the observation,
initial-condition, and boundary losses and includes a coefficient
smoothness penalty with weight $10^{-5}$. This penalty is the mean
of the squared first differences between adjacent basis coefficients.

\subsection{Evaluation Protocol}\label{app:evaluation_protocol}
For a reference array $v^\star$ and its prediction $v$, the reported
relative $L^2$ error is
\[
\mathrm{err}_v=\frac{\|v-v^\star\|_2}{\|v^\star\|_2}.
\]
Parabolic state error uses the full $50\times50\times50$ space--time
grid on $[0,T]\times[0,1]^2$, whereas its source error uses the
$50\times50$ spatial grid. Elliptic state and source errors use the
$100\times100$ grid, and Darcy state and permeability errors use the
$101\times101$ grid. Fisher--KPP state error is evaluated on the reference grid at $T=1$.
The reaction-rate error is evaluated on an $81\times81$ grid against
the bilinear interpolant of $r_h$ from the $65\times65$ reference grid. Table~\ref{tab:main} reports the mean and sample
standard deviation, with divisor $n-1$, over the seeds listed in
Table~\ref{tab:hyperparameters}. For the shared Fisher--KPP dataset,
this variation reflects training randomness with fixed observation noise.

\section{Additional Experiments}\label{app:additional_experiments}
The additional experiments assess computational cost and recovery
accuracy under different time budgets, observation-noise levels, and
observation counts.

\subsection{Computational Cost}\label{app:computational_cost}
We measure the computational cost on NVIDIA RTX 5090 GPUs with
PyTorch 2.14.1, with one run per GPU at a time. Each GPU-trained
method performs 400k state-network updates. Table~\ref{tab:app_cost} reports
time per update and peak allocated GPU memory over three seeds for
Parabolic, Elliptic, and Darcy and ten seeds for Fisher--KPP. Timing
uses CUDA synchronization and sums the measured update segments,
including CPU coefficient solves and GPU--CPU transfers; data
preparation, initial setup, and evaluation are excluded. GPU memory
does not include the CPU workspace of the NNLS solver.

VP-PINNs have nearly the same update cost as Basis-PINN on Parabolic
and a 27\% higher cost on Elliptic. On Darcy and Fisher--KPP, the
cost ratios are 3.07 and 2.65, respectively. The CPU computations and
transfers account for approximately 41\% and 38\% of the update
time for VP-PINNs on these two problems. Peak allocated GPU memory remains
essentially the same as for Basis-PINN on all four problems. The
larger Elliptic memory footprint is shared by both basis methods.
The next experiment compares recovery accuracy with this update
cost included in the time budget.

VarPro-F1 uses a CPU solver with its native stopping criteria, so
the GPU quantities in Table~\ref{tab:app_cost} are not applicable.
Its CPU runtimes are $0.04859\pm0.02561$, $0.8570\pm0.005413$,
$15.25\pm5.068$, and $2.382\pm0.6557$ seconds for Parabolic,
Elliptic, Darcy, and Fisher--KPP, respectively (mean $\pm$ sample SD).

\begin{table*}[tp]
\centering
{\small
\textit{Time per update (ms) / peak allocated GPU memory (MiB)}\par\vspace{3pt}
\setlength{\tabcolsep}{2pt}
\begin{tabular*}{\textwidth}{@{\extracolsep{\fill}}lrrrrrrr@{}}
\toprule
Problem & Vanilla & h-PINN & Vanilla ($\lambda$) & MultiAdam & BPN & Basis-PINN & VP-PINN \\
\midrule
Parabolic & 5.22 / 97.2 & 5.65 / 97.2 & 5.25 / 97.2 & 8.70 / 97.3 & 7.94 / 103.3 & 4.89 / 97.3 & 4.87 / 97.3 \\
Elliptic & 7.90 / 111.9 & 9.03 / 112.7 & 7.90 / 111.9 & 11.60 / 105.6 & 9.39 / 133.7 & 5.94 / 405.0 & 7.54 / 405.0 \\
Darcy & 7.61 / 141.2 & 7.75 / 141.2 & 7.55 / 141.2 & 6.88 / 154.7 & 10.33 / 318.0 & 8.02 / 142.2 & 24.58 / 142.2 \\
Fisher--KPP & 9.70 / 135.3 & 9.09 / 135.3 & 9.01 / 135.3 & 15.32 / 152.0 & 10.68 / 307.7\,$^{\ddagger}$ & 9.38 / 137.2 & 24.88 / 137.2 \\
\bottomrule
\end{tabular*}\par
}\par
\caption{Cost over 400k updates, averaged over the seeds in Table~\ref{tab:hyperparameters}. Each entry gives training time per update (ms) / peak allocated GPU memory (MiB). Times include CPU solves and transfers but exclude setup and evaluation. Memory excludes CPU workspace. VarPro-F1 uses a CPU solver and is omitted. $\ddagger$: Fisher--KPP BPN results precede the observation-coordinate correction.}
\label{tab:app_cost}
\end{table*}

\subsection{Accuracy under a Matched Time Budget}\label{app:matched_time}
For each seed, we set the budget to half of the measured time required
by VP-PINNs to complete 400k updates. At this budget, we use the last
recorded error at or before the corresponding time. If a method
finishes 400k updates earlier, its final error is retained, with no
additional training beyond that update limit. Table~\ref{tab:app_matched_time}
reports the resulting state and target errors and the mean time
budget for each problem. The comparison includes the seven GPU-trained
methods; VarPro-F1 has no time-resolved CPU results. The archived
Fisher--KPP BPN results precede the observation-coordinate correction
and are marked separately in both cost tables.

Under this time budget, VP-PINNs attain the lowest mean
target errors on Parabolic, Elliptic, and Darcy. Relative to
Basis-PINN, the reductions are approximately 36\%, 51\%, and 90\%,
respectively. On Darcy, the mean permeability error is
$6.977\times10^{-4}$, compared with $6.743\times10^{-3}$ for
Basis-PINN, which has already completed all 400k updates by this
budget. On Parabolic, VP-PINNs recover the source more accurately
even though Basis-PINN has a lower mean state error. These results
show that the benefit in inverse recovery can persist when the
coefficient-solve cost is included in the comparison. On Fisher--KPP,
Basis-PINN is more accurate at this budget, while VP-PINNs have the
second-lowest mean state and target errors.

\begin{table*}[tp]
\centering
{\small
\setlength{\tabcolsep}{2pt}
\textbf{(a) State error $\mathrm{err}_u$}\par
\begin{tabular}{@{}lcccc@{}}
\toprule
\appm{\textbf{Method}} & \appv{\shortstack[c]{\textbf{Parabolic}\\$t=16.22$ min}} & \appv{\shortstack[c]{\textbf{Elliptic}\\$t=25.14$ min}} & \appv{\shortstack[c]{\textbf{Darcy}\\$t=81.95$ min}} & \appv{\shortstack[c]{\textbf{Fisher--KPP}\\$t=82.93$ min}} \\
\midrule
\appm{Vanilla} & \appv{\res{\sci{4.837}{-2}}{\sci{4.727}{-3}}} & \appv{\res{\sci{1.779}{-2}}{\sci{1.363}{-2}}} & \appv{\res{\sci{5.333}{-3}}{\sci{1.828}{-3}}} & \appv{\res{\sci{3.118}{-3}}{\sci{2.480}{-4}}} \\
\appm{h-PINN} & \appv{\res{\sci{1.815}{-2}}{\sci{2.504}{-3}}} & \appv{\res{\sci{1.484}{-2}}{\sci{8.976}{-3}}} & \appv{\res{\sci{3.969}{-3}}{\sci{6.812}{-4}}} & \appv{\res{\sci{6.251}{-3}}{\sci{7.070}{-4}}} \\
\appm{Vanilla ($\lambda$)} & \appv{\secondres{\sci{6.971}{-3}}{\sci{1.334}{-3}}} & \appv{\secondres{\sci{1.409}{-2}}{\sci{1.539}{-3}}} & \appv{\res{\sci{9.255}{-4}}{\sci{1.463}{-4}}} & \appv{\res{\sci{1.049}{-2}}{\sci{1.910}{-3}}} \\
\appm{MultiAdam} & \appv{\res{\sci{9.828}{-1}}{\sci{6.025}{-3}}\,$^{\dagger}$} & \appv{\res{\sci{1.937}{-2}}{\sci{8.337}{-3}}} & \appv{\res{\sci{3.600}{-2}}{\sci{3.093}{-2}}} & \appv{\res{\sci{5.531}{-1}}{\sci{1.943}{-1}}\,$^{\dagger}$} \\
\appm{BPN} & \appv{\res{\sci{3.828}{-2}}{\sci{1.051}{-2}}} & \appv{\res{\sci{6.436}{+0}}{\sci{4.006}{-1}}\,$^{\dagger}$} & \appv{\res{\sci{2.123}{-3}}{\sci{2.341}{-4}}} & \appv{\res{\sci{1.952}{-1}}{\sci{1.131}{-1}}\,$^{\ddagger}$} \\
\appm{VarPro-F1} & \appv{n/a} & \appv{n/a} & \appv{n/a} & \appv{n/a} \\
\appm{Basis-PINN} & \appv{\bestres{\sci{6.015}{-3}}{\sci{2.242}{-3}}} & \appv{\res{\sci{2.121}{-2}}{\sci{1.424}{-3}}} & \appv{\secondres{\sci{6.133}{-4}}{\sci{1.987}{-6}}} & \appv{\bestres{\sci{1.646}{-3}}{\sci{6.746}{-5}}} \\
\midrule
\appm{VP-PINN (Ours)} & \appv{\res{\sci{8.121}{-3}}{\sci{7.599}{-3}}} & \appv{\bestres{\sci{9.325}{-3}}{\sci{4.037}{-3}}} & \appv{\bestres{\sci{3.423}{-4}}{\sci{3.924}{-4}}} & \appv{\secondres{\sci{2.634}{-3}}{\sci{7.919}{-4}}} \\
\bottomrule
\end{tabular}\par
\vspace{4pt}
\textbf{(b) Unknown target function error}\par
\begin{tabular}{@{}lcccc@{}}
\toprule
\appm{\textbf{Method}} & \appv{\shortstack[c]{\textbf{Parabolic}\\$t=16.22$ min}} & \appv{\shortstack[c]{\textbf{Elliptic}\\$t=25.14$ min}} & \appv{\shortstack[c]{\textbf{Darcy}\\$t=81.95$ min}} & \appv{\shortstack[c]{\textbf{Fisher--KPP}\\$t=82.93$ min}} \\
\midrule
\appm{Vanilla} & \appv{\res{\sci{2.642}{-1}}{\sci{4.295}{-2}}} & \appv{\res{\sci{4.978}{-2}}{\sci{3.572}{-2}}} & \appv{\res{\sci{3.674}{-2}}{\sci{1.154}{-2}}} & \appv{\res{\sci{3.366}{-2}}{\sci{3.823}{-3}}} \\
\appm{h-PINN} & \appv{\res{\sci{9.762}{-2}}{\sci{1.725}{-2}}} & \appv{\res{\sci{4.332}{-2}}{\sci{3.310}{-2}}} & \appv{\res{\sci{2.408}{-2}}{\sci{9.232}{-4}}} & \appv{\res{\sci{7.266}{-2}}{\sci{5.618}{-3}}} \\
\appm{Vanilla ($\lambda$)} & \appv{\res{\sci{6.204}{-2}}{\sci{1.272}{-2}}} & \appv{\secondres{\sci{2.684}{-2}}{\sci{4.846}{-3}}} & \appv{\res{\sci{8.210}{-3}}{\sci{1.323}{-3}}} & \appv{\res{\sci{1.666}{-1}}{\sci{1.846}{-2}}} \\
\appm{MultiAdam} & \appv{\res{\sci{9.989}{-1}}{\sci{1.189}{-3}}\,$^{\dagger}$} & \appv{\res{\sci{3.955}{-2}}{\sci{1.873}{-2}}} & \appv{\res{\sci{1.285}{-1}}{\sci{1.103}{-1}}} & \appv{\res{\sci{7.675}{-1}}{\sci{2.912}{-1}}\,$^{\dagger}$} \\
\appm{BPN} & \appv{\res{\sci{3.975}{-1}}{\sci{6.690}{-2}}} & \appv{\res{\sci{9.048}{-1}}{\sci{5.395}{-2}}\,$^{\dagger}$} & \appv{\res{\sci{1.415}{-2}}{\sci{8.907}{-4}}} & \appv{\res{\sci{2.317}{-1}}{\sci{1.534}{-1}}\,$^{\ddagger}$} \\
\appm{VarPro-F1} & \appv{n/a} & \appv{n/a} & \appv{n/a} & \appv{n/a} \\
\appm{Basis-PINN} & \appv{\secondres{\sci{1.881}{-2}}{\sci{4.725}{-3}}} & \appv{\res{\sci{4.563}{-2}}{\sci{1.795}{-2}}} & \appv{\secondres{\sci{6.743}{-3}}{\sci{1.623}{-4}}} & \appv{\bestres{\sci{4.939}{-3}}{\sci{2.022}{-4}}} \\
\midrule
\appm{VP-PINN (Ours)} & \appv{\bestres{\sci{1.203}{-2}}{\sci{2.484}{-3}}} & \appv{\bestres{\sci{2.225}{-2}}{\sci{9.628}{-3}}} & \appv{\bestres{\sci{6.977}{-4}}{\sci{3.136}{-4}}} & \appv{\secondres{\sci{6.638}{-3}}{\sci{1.809}{-4}}} \\
\bottomrule
\end{tabular}\par
}\par
\caption{Relative $L^2$ errors at half of the training time for VP-PINNs in each seed (mean $\pm$ sample SD; same seeds as Table~\ref{tab:app_cost}). Headers show mean budgets. Boldface and underlining mark the lowest and second-lowest means. For Darcy, all six GPU baselines use their final 400k-update errors; for Fisher--KPP, the same holds except for MultiAdam. $\dagger$: mean error $\geq0.5$. $\ddagger$: Fisher--KPP BPN results precede the observation-coordinate correction. VarPro-F1 has no time-resolved CPU results (n/a).}
\label{tab:app_matched_time}
\end{table*}

\subsection{Robustness to Observation Noise}\label{app:observation_noise}
We compare the eight methods at observation-noise levels of 1\%, 5\%,
and 10\%. The baseline observation counts are 2,500 for Parabolic,
1,250 for Elliptic, 256 for Darcy, and 1,200 for Fisher--KPP. Noise
levels are measured relative to the clean-observation standard deviation.
Fisher--KPP BPN retains its own sampling and noise construction.
Adam-based methods use 400k state-network updates, while VarPro-F1 uses its native
solver stopping criteria.

The noise results use seeds 42--44 for Parabolic and Elliptic,
100--102 for Darcy, and 100--109 for Fisher--KPP. The Fisher--KPP
1\% noise results are reproduced from Table~\ref{tab:main}; the 5\% and
10\% results are from the additional noise experiments.
Tables~\ref{tab:app_noise_state}
and~\ref{tab:app_noise_target} report state and target errors separately.
The targets are the source $f$ for Parabolic and Elliptic, permeability
$\kappa$ for Darcy, and reaction rate $r$ for Fisher--KPP. Standard
deviations describe variation across the reported seeds; these runs
do not generally provide independent noise realizations.

On Elliptic, VP-PINNs attain the lowest mean source errors at all three
noise levels, approximately 53--61\% lower than those of Basis-PINN.
On Parabolic, they attain the lowest mean source error at 1\% and 5\%
noise and the second-lowest at 10\%.

On Fisher--KPP, VP-PINNs attain the lowest mean reaction-rate error at
1\% noise and the second-lowest at 5\% and 10\%. The second-lowest mean
target errors on Parabolic and Fisher--KPP are less than 4\% higher
than the corresponding errors of Basis-PINN. For Darcy, other methods
attain lower mean permeability errors at all three noise levels.

\begin{table*}[tp]
\centering
{\small
\setlength{\tabcolsep}{2pt}
\textbf{(a) Observation noise: 1\%}\par
\begin{tabular}{@{}lcccc@{}}
\toprule
\appm{\textbf{Method}} & \appv{\textbf{Parabolic}} & \appv{\textbf{Elliptic}} & \appv{\textbf{Darcy}} & \appv{\textbf{Fisher--KPP}} \\
\midrule
\appm{Vanilla} & \appv{\res{\sci{3.771}{-2}}{\sci{1.515}{-2}}} & \appv{\res{\sci{1.259}{-2}}{\sci{7.198}{-3}}} & \appv{\res{\sci{5.206}{-3}}{\sci{1.791}{-3}}} & \appv{\res{\sci{3.017}{-3}}{\sci{3.284}{-4}}} \\
\appm{h-PINN} & \appv{\res{\sci{3.999}{-2}}{\sci{1.657}{-3}}} & \appv{\secondres{\sci{1.232}{-2}}{\sci{2.028}{-4}}} & \appv{\res{\sci{3.658}{-3}}{\sci{3.014}{-4}}} & \appv{\res{\sci{5.934}{-3}}{\sci{6.437}{-4}}} \\
\appm{Vanilla ($\lambda$)} & \appv{\res{\sci{5.098}{-3}}{\sci{1.195}{-3}}} & \appv{\res{\sci{1.322}{-2}}{\sci{1.530}{-3}}} & \appv{\res{\sci{1.972}{-3}}{\sci{6.073}{-5}}} & \appv{\res{\sci{9.807}{-3}}{\sci{1.477}{-3}}} \\
\appm{MultiAdam} & \appv{\res{\sci{1.046}{+0}}{\sci{5.525}{-2}}\,$^{\dagger}$} & \appv{\res{\sci{4.506}{-2}}{\sci{3.410}{-3}}} & \appv{\res{\sci{3.639}{-2}}{\sci{3.022}{-2}}} & \appv{\res{\sci{5.403}{-1}}{\sci{1.473}{-1}}\,$^\dagger$} \\
\appm{BPN} & \appv{\res{\sci{8.843}{-2}}{\sci{4.464}{-2}}} & \appv{\res{\sci{1.411}{+1}}{\sci{7.762}{+0}}\,$^{\dagger}$} & \appv{\res{\sci{2.637}{-3}}{\sci{2.261}{-4}}} & \appv{\res{\sci{2.504}{-1}}{\sci{2.140}{-1}}} \\
\appm{VarPro-F1} & \appv{\res{\sci{7.949}{-1}}{\sci{1.405}{-2}}\,$^{\dagger}$} & \appv{\res{\sci{2.126}{-2}}{\sci{2.835}{-2}}} & \appv{\bestres{\sci{1.779}{-3}}{\sci{2.818}{-4}}} & \appv{\res{\sci{4.021}{-1}}{\sci{4.592}{-3}}} \\
\appm{Basis-PINN} & \appv{\bestres{\sci{3.519}{-3}}{\sci{1.027}{-4}}} & \appv{\res{\sci{1.672}{-2}}{\sci{1.433}{-3}}} & \appv{\secondres{\sci{1.781}{-3}}{\sci{1.200}{-4}}} & \appv{\secondres{\sci{1.641}{-3}}{\sci{6.531}{-5}}} \\
\midrule
\appm{VP-PINN (Ours)} & \appv{\secondres{\sci{4.973}{-3}}{\sci{2.433}{-3}}} & \appv{\bestres{\sci{8.447}{-3}}{\sci{3.808}{-3}}} & \appv{\res{\sci{1.864}{-3}}{\sci{1.962}{-4}}} & \appv{\bestres{\sci{1.510}{-3}}{\sci{4.893}{-5}}} \\
\bottomrule
\end{tabular}\par
\vspace{4pt}
\textbf{(b) Observation noise: 5\%}\par
\begin{tabular}{@{}lcccc@{}}
\toprule
\appm{\textbf{Method}} & \appv{\textbf{Parabolic}} & \appv{\textbf{Elliptic}} & \appv{\textbf{Darcy}} & \appv{\textbf{Fisher--KPP}} \\
\midrule
\appm{Vanilla} & \appv{\res{\sci{3.765}{-2}}{\sci{1.418}{-2}}} & \appv{\secondres{\sci{1.270}{-2}}{\sci{7.380}{-3}}} & \appv{\bestres{\sci{6.081}{-3}}{\sci{1.403}{-3}}} & \appv{\res{\sci{1.702}{-2}}{\sci{6.445}{-4}}} \\
\appm{h-PINN} & \appv{\res{\sci{3.784}{-2}}{\sci{5.842}{-3}}} & \appv{\res{\sci{1.349}{-2}}{\sci{1.790}{-3}}} & \appv{\res{\sci{6.661}{-3}}{\sci{7.239}{-4}}} & \appv{\res{\sci{4.068}{-2}}{\sci{5.780}{-3}}} \\
\appm{Vanilla ($\lambda$)} & \appv{\res{\sci{5.635}{-3}}{\sci{2.798}{-3}}} & \appv{\res{\sci{1.550}{-2}}{\sci{8.179}{-4}}} & \appv{\res{\sci{9.917}{-3}}{\sci{1.279}{-3}}} & \appv{\res{\sci{3.930}{-2}}{\sci{3.978}{-3}}} \\
\appm{MultiAdam} & \appv{\res{\sci{1.016}{+0}}{\sci{1.987}{-2}}\,$^{\dagger}$} & \appv{\res{\sci{2.724}{-2}}{\sci{5.032}{-3}}} & \appv{\res{\sci{3.840}{-2}}{\sci{2.667}{-2}}} & \appv{\res{\sci{5.828}{-1}}{\sci{1.110}{-1}}\,$^{\dagger}$} \\
\appm{BPN} & \appv{\res{\sci{6.244}{-2}}{\sci{3.049}{-2}}} & \appv{\res{\sci{1.604}{+1}}{\sci{8.284}{-1}}\,$^{\dagger}$} & \appv{\res{\sci{7.240}{-3}}{\sci{4.521}{-4}}} & \appv{\res{\sci{2.626}{-1}}{\sci{2.320}{-1}}} \\
\appm{VarPro-F1} & \appv{\res{\sci{7.947}{-1}}{\sci{1.406}{-2}}\,$^{\dagger}$} & \appv{\res{\sci{2.221}{-2}}{\sci{2.907}{-2}}} & \appv{\secondres{\sci{6.635}{-3}}{\sci{2.044}{-3}}} & \appv{\res{\sci{4.025}{-1}}{\sci{4.618}{-3}}} \\
\appm{Basis-PINN} & \appv{\bestres{\sci{4.087}{-3}}{\sci{3.596}{-4}}} & \appv{\res{\sci{1.761}{-2}}{\sci{3.295}{-3}}} & \appv{\res{\sci{7.117}{-3}}{\sci{4.666}{-4}}} & \appv{\secondres{\sci{6.188}{-3}}{\sci{1.011}{-4}}} \\
\midrule
\appm{VP-PINN (Ours)} & \appv{\secondres{\sci{4.106}{-3}}{\sci{5.178}{-4}}} & \appv{\bestres{\sci{1.096}{-2}}{\sci{1.207}{-4}}} & \appv{\res{\sci{7.500}{-3}}{\sci{5.130}{-4}}} & \appv{\bestres{\sci{6.177}{-3}}{\sci{9.665}{-5}}} \\
\bottomrule
\end{tabular}\par
\vspace{4pt}
\textbf{(c) Observation noise: 10\%}\par
\begin{tabular}{@{}lcccc@{}}
\toprule
\appm{\textbf{Method}} & \appv{\textbf{Parabolic}} & \appv{\textbf{Elliptic}} & \appv{\textbf{Darcy}} & \appv{\textbf{Fisher--KPP}} \\
\midrule
\appm{Vanilla} & \appv{\res{\sci{3.725}{-2}}{\sci{1.160}{-2}}} & \appv{\bestres{\sci{1.342}{-2}}{\sci{7.841}{-3}}} & \appv{\bestres{\sci{8.868}{-3}}{\sci{1.510}{-3}}} & \appv{\res{\sci{3.952}{-2}}{\sci{2.069}{-3}}} \\
\appm{h-PINN} & \appv{\res{\sci{4.000}{-2}}{\sci{4.235}{-3}}} & \appv{\res{\sci{1.545}{-2}}{\sci{3.856}{-3}}} & \appv{\secondres{\sci{1.264}{-2}}{\sci{1.067}{-3}}} & \appv{\res{\sci{8.060}{-2}}{\sci{7.894}{-3}}} \\
\appm{Vanilla ($\lambda$)} & \appv{\res{\sci{6.096}{-3}}{\sci{3.868}{-4}}} & \appv{\res{\sci{2.777}{-2}}{\sci{1.045}{-2}}} & \appv{\res{\sci{2.084}{-2}}{\sci{2.312}{-3}}} & \appv{\res{\sci{7.803}{-2}}{\sci{8.095}{-3}}} \\
\appm{MultiAdam} & \appv{\res{\sci{1.218}{+0}}{\sci{1.897}{-1}}\,$^{\dagger}$} & \appv{\res{\sci{4.428}{-2}}{\sci{1.303}{-2}}} & \appv{\res{\sci{4.026}{-2}}{\sci{2.354}{-2}}} & \appv{\res{\sci{6.054}{-1}}{\sci{1.306}{-1}}\,$^{\dagger}$} \\
\appm{BPN} & \appv{\res{\sci{5.896}{-2}}{\sci{2.145}{-2}}} & \appv{\res{\sci{2.445}{+1}}{\sci{7.068}{+0}}\,$^{\dagger}$} & \appv{\res{\sci{1.366}{-2}}{\sci{8.486}{-4}}} & \appv{\res{\sci{1.883}{-1}}{\sci{1.304}{-1}}} \\
\appm{VarPro-F1} & \appv{\res{\sci{7.946}{-1}}{\sci{1.408}{-2}}\,$^{\dagger}$} & \appv{\res{\sci{2.366}{-2}}{\sci{2.982}{-2}}} & \appv{\res{\sci{1.267}{-2}}{\sci{4.020}{-3}}} & \appv{\res{\sci{4.031}{-1}}{\sci{4.589}{-3}}} \\
\appm{Basis-PINN} & \appv{\bestres{\sci{5.225}{-3}}{\sci{1.689}{-4}}} & \appv{\res{\sci{2.976}{-2}}{\sci{1.875}{-2}}} & \appv{\res{\sci{1.322}{-2}}{\sci{8.660}{-4}}} & \appv{\bestres{\sci{1.150}{-2}}{\sci{3.108}{-4}}} \\
\midrule
\appm{VP-PINN (Ours)} & \appv{\secondres{\sci{5.540}{-3}}{\sci{4.260}{-4}}} & \appv{\secondres{\sci{1.532}{-2}}{\sci{6.063}{-3}}} & \appv{\res{\sci{1.323}{-2}}{\sci{7.021}{-4}}} & \appv{\secondres{\sci{1.165}{-2}}{\sci{4.423}{-4}}} \\
\bottomrule
\end{tabular}\par
}\par
\caption{Relative $L^2$ errors in the state under observation noise (mean $\pm$ sample SD). Fisher--KPP uses 10 seeds and the other problems use 3. The Fisher--KPP 1\% results are reproduced from Table~\ref{tab:main}. Boldface and underlining mark the lowest and second-lowest means; $\dagger$ denotes a mean error $\geq0.5$.}
\label{tab:app_noise_state}
\label{tab:app_noise}
\end{table*}

\begin{table*}[tp]
\centering
{\small
\setlength{\tabcolsep}{2pt}
\textbf{(a) Observation noise: 1\%}\par
\begin{tabular}{@{}lcccc@{}}
\toprule
\appm{\textbf{Method}} & \appv{\textbf{Parabolic}} & \appv{\textbf{Elliptic}} & \appv{\textbf{Darcy}} & \appv{\textbf{Fisher--KPP}} \\
\midrule
\appm{Vanilla} & \appv{\res{\sci{2.448}{-1}}{\sci{9.427}{-2}}} & \appv{\res{\sci{3.519}{-2}}{\sci{1.659}{-2}}} & \appv{\res{\sci{3.572}{-2}}{\sci{1.093}{-2}}} & \appv{\res{\sci{3.308}{-2}}{\sci{3.645}{-3}}} \\
\appm{h-PINN} & \appv{\res{\sci{6.887}{-2}}{\sci{4.042}{-3}}} & \appv{\res{\sci{2.589}{-2}}{\sci{5.242}{-3}}} & \appv{\res{\sci{2.438}{-2}}{\sci{9.326}{-4}}} & \appv{\res{\sci{7.219}{-2}}{\sci{6.805}{-3}}} \\
\appm{Vanilla ($\lambda$)} & \appv{\res{\sci{4.661}{-2}}{\sci{1.167}{-2}}} & \appv{\secondres{\sci{2.497}{-2}}{\sci{3.469}{-3}}} & \appv{\res{\sci{1.266}{-2}}{\sci{1.179}{-3}}} & \appv{\res{\sci{1.705}{-1}}{\sci{2.378}{-2}}} \\
\appm{MultiAdam} & \appv{\res{\sci{1.000}{+0}}{\sci{1.325}{-4}}\,$^{\dagger}$} & \appv{\res{\sci{6.574}{-2}}{\sci{1.311}{-2}}} & \appv{\res{\sci{1.312}{-1}}{\sci{1.055}{-1}}} & \appv{\res{\sci{1.305}{+0}}{\sci{4.967}{-1}}\,$^\dagger$} \\
\appm{BPN} & \appv{\res{\sci{9.184}{-1}}{\sci{2.995}{-1}}\,$^{\dagger}$} & \appv{\res{\sci{4.752}{+0}}{\sci{3.132}{+0}}\,$^{\dagger}$} & \appv{\res{\sci{1.706}{-2}}{\sci{3.529}{-4}}} & \appv{\res{\sci{2.796}{-1}}{\sci{2.108}{-1}}} \\
\appm{VarPro-F1} & \appv{\res{\sci{8.409}{-1}}{\sci{2.984}{-2}}\,$^{\dagger}$} & \appv{\res{\sci{4.999}{-2}}{\sci{6.445}{-2}}} & \appv{\bestres{\sci{1.217}{-2}}{\sci{1.787}{-3}}} & \appv{\res{\sci{3.647}{-1}}{\sci{1.639}{-2}}} \\
\appm{Basis-PINN} & \appv{\secondres{\sci{1.356}{-2}}{\sci{1.249}{-3}}} & \appv{\res{\sci{3.567}{-2}}{\sci{1.042}{-2}}} & \appv{\secondres{\sci{1.220}{-2}}{\sci{6.263}{-4}}} & \appv{\secondres{\sci{4.963}{-3}}{\sci{2.269}{-4}}} \\
\midrule
\appm{VP-PINN (Ours)} & \appv{\bestres{\sci{1.162}{-2}}{\sci{9.071}{-4}}} & \appv{\bestres{\sci{1.607}{-2}}{\sci{8.064}{-3}}} & \appv{\res{\sci{1.349}{-2}}{\sci{2.279}{-3}}} & \appv{\bestres{\sci{4.381}{-3}}{\sci{2.178}{-4}}} \\
\bottomrule
\end{tabular}\par
\vspace{4pt}
\textbf{(b) Observation noise: 5\%}\par
\begin{tabular}{@{}lcccc@{}}
\toprule
\appm{\textbf{Method}} & \appv{\textbf{Parabolic}} & \appv{\textbf{Elliptic}} & \appv{\textbf{Darcy}} & \appv{\textbf{Fisher--KPP}} \\
\midrule
\appm{Vanilla} & \appv{\res{\sci{2.496}{-1}}{\sci{9.368}{-2}}} & \appv{\res{\sci{3.557}{-2}}{\sci{1.733}{-2}}} & \appv{\secondres{\sci{3.414}{-2}}{\sci{6.146}{-3}}} & \appv{\res{\sci{1.674}{-1}}{\sci{1.182}{-2}}} \\
\appm{h-PINN} & \appv{\res{\sci{6.849}{-2}}{\sci{1.159}{-3}}} & \appv{\res{\sci{2.607}{-2}}{\sci{4.551}{-3}}} & \appv{\res{\sci{3.501}{-2}}{\sci{1.875}{-3}}} & \appv{\res{\sci{5.102}{-1}}{\sci{2.977}{-2}}\,$^{\dagger}$} \\
\appm{Vanilla ($\lambda$)} & \appv{\res{\sci{4.228}{-2}}{\sci{1.128}{-2}}} & \appv{\secondres{\sci{2.562}{-2}}{\sci{2.005}{-3}}} & \appv{\res{\sci{8.252}{-2}}{\sci{2.217}{-2}}} & \appv{\res{\sci{8.264}{-1}}{\sci{6.057}{-2}}\,$^{\dagger}$} \\
\appm{MultiAdam} & \appv{\res{\sci{1.000}{+0}}{\sci{2.193}{-4}}\,$^{\dagger}$} & \appv{\res{\sci{4.780}{-2}}{\sci{1.385}{-3}}} & \appv{\res{\sci{1.412}{-1}}{\sci{8.737}{-2}}} & \appv{\res{\sci{9.244}{-1}}{\sci{2.087}{-1}}\,$^{\dagger}$} \\
\appm{BPN} & \appv{\res{\sci{6.350}{-1}}{\sci{1.067}{-1}}\,$^{\dagger}$} & \appv{\res{\sci{4.069}{+0}}{\sci{5.358}{-1}}\,$^{\dagger}$} & \appv{\res{\sci{3.906}{-2}}{\sci{1.616}{-4}}} & \appv{\res{\sci{2.645}{-1}}{\sci{1.871}{-1}}} \\
\appm{VarPro-F1} & \appv{\res{\sci{8.409}{-1}}{\sci{2.982}{-2}}\,$^{\dagger}$} & \appv{\res{\sci{5.200}{-2}}{\sci{6.603}{-2}}} & \appv{\bestres{\sci{3.374}{-2}}{\sci{9.376}{-3}}} & \appv{\res{\sci{3.653}{-1}}{\sci{1.663}{-2}}} \\
\appm{Basis-PINN} & \appv{\secondres{\sci{1.402}{-2}}{\sci{8.169}{-4}}} & \appv{\res{\sci{3.761}{-2}}{\sci{8.583}{-3}}} & \appv{\res{\sci{3.814}{-2}}{\sci{1.675}{-3}}} & \appv{\bestres{\sci{1.401}{-2}}{\sci{4.348}{-4}}} \\
\midrule
\appm{VP-PINN (Ours)} & \appv{\bestres{\sci{1.302}{-2}}{\sci{2.960}{-3}}} & \appv{\bestres{\sci{1.768}{-2}}{\sci{5.341}{-3}}} & \appv{\res{\sci{4.212}{-2}}{\sci{1.681}{-3}}} & \appv{\secondres{\sci{1.412}{-2}}{\sci{4.289}{-4}}} \\
\bottomrule
\end{tabular}\par
\vspace{4pt}
\textbf{(c) Observation noise: 10\%}\par
\begin{tabular}{@{}lcccc@{}}
\toprule
\appm{\textbf{Method}} & \appv{\textbf{Parabolic}} & \appv{\textbf{Elliptic}} & \appv{\textbf{Darcy}} & \appv{\textbf{Fisher--KPP}} \\
\midrule
\appm{Vanilla} & \appv{\res{\sci{2.468}{-1}}{\sci{7.925}{-2}}} & \appv{\res{\sci{3.750}{-2}}{\sci{1.669}{-2}}} & \appv{\bestres{\sci{3.886}{-2}}{\sci{3.543}{-3}}} & \appv{\res{\sci{4.180}{-1}}{\sci{3.701}{-2}}} \\
\appm{h-PINN} & \appv{\res{\sci{7.097}{-2}}{\sci{3.690}{-3}}} & \appv{\secondres{\sci{2.933}{-2}}{\sci{6.258}{-3}}} & \appv{\res{\sci{6.336}{-2}}{\sci{4.487}{-3}}} & \appv{\res{\sci{9.096}{-1}}{\sci{4.693}{-2}}\,$^{\dagger}$} \\
\appm{Vanilla ($\lambda$)} & \appv{\res{\sci{4.714}{-2}}{\sci{7.384}{-3}}} & \appv{\res{\sci{3.687}{-2}}{\sci{1.142}{-2}}} & \appv{\res{\sci{1.854}{-1}}{\sci{4.048}{-2}}} & \appv{\res{\sci{1.428}{+0}}{\sci{8.540}{-2}}\,$^{\dagger}$} \\
\appm{MultiAdam} & \appv{\res{\sci{9.997}{-1}}{\sci{3.081}{-4}}\,$^{\dagger}$} & \appv{\res{\sci{7.949}{-2}}{\sci{3.495}{-2}}} & \appv{\res{\sci{1.490}{-1}}{\sci{7.462}{-2}}} & \appv{\res{\sci{9.835}{-1}}{\sci{2.471}{-1}}\,$^{\dagger}$} \\
\appm{BPN} & \appv{\res{\sci{6.937}{-1}}{\sci{2.470}{-1}}\,$^{\dagger}$} & \appv{\res{\sci{8.200}{+0}}{\sci{6.212}{+0}}\,$^{\dagger}$} & \appv{\res{\sci{6.893}{-2}}{\sci{1.195}{-3}}} & \appv{\res{\sci{2.138}{-1}}{\sci{1.408}{-1}}} \\
\appm{VarPro-F1} & \appv{\res{\sci{8.408}{-1}}{\sci{2.980}{-2}}\,$^{\dagger}$} & \appv{\res{\sci{5.514}{-2}}{\sci{6.761}{-2}}} & \appv{\secondres{\sci{5.995}{-2}}{\sci{1.694}{-2}}} & \appv{\res{\sci{3.665}{-1}}{\sci{1.654}{-2}}} \\
\appm{Basis-PINN} & \appv{\bestres{\sci{1.698}{-2}}{\sci{1.978}{-3}}} & \appv{\res{\sci{6.012}{-2}}{\sci{3.199}{-2}}} & \appv{\res{\sci{6.543}{-2}}{\sci{1.901}{-3}}} & \appv{\bestres{\sci{2.365}{-2}}{\sci{1.443}{-3}}} \\
\midrule
\appm{VP-PINN (Ours)} & \appv{\secondres{\sci{1.758}{-2}}{\sci{3.181}{-3}}} & \appv{\bestres{\sci{2.371}{-2}}{\sci{2.759}{-3}}} & \appv{\res{\sci{6.602}{-2}}{\sci{1.182}{-3}}} & \appv{\secondres{\sci{2.452}{-2}}{\sci{1.982}{-3}}} \\
\bottomrule
\end{tabular}\par
}\par
\caption{Relative $L^2$ errors in the target functions under observation noise (mean $\pm$ sample SD). Fisher--KPP uses 10 seeds and the other problems use 3. The Fisher--KPP 1\% results are reproduced from Table~\ref{tab:main}. Boldface and underlining mark the lowest and second-lowest means; $\dagger$ denotes a mean error $\geq0.5$.}
\label{tab:app_noise_target}
\end{table*}

\subsection{Observation Data Fraction}\label{app:observation_count}
We retain 90\%, 70\%, and 50\% of the baseline observation counts.
The corresponding counts are 2,250/1,750/1,250 for Parabolic,
1,125/875/625 for Elliptic, 230/179/128 for Darcy, and
1,080/840/600 for Fisher--KPP. The headers in
Tables~\ref{tab:app_observation_state}
and~\ref{tab:app_observation_target} give the actual integer counts.

Parabolic, Elliptic, and Darcy use noiseless observations and the same
three-seed sets as the noise experiments. Fisher--KPP retains 1\%
noise and uses the seven common seeds 100--106 available for all eight
methods at each observation count. The training and solver budgets are the same as those used in
the noise experiments.

VP-PINNs attain the lowest mean target error in all twelve combinations of the four problems and the three observation fractions. They also achieve the lowest mean state error in ten of these settings. The largest improvement over Basis-PINN occurs on Darcy, where the mean permeability error is approximately 88--93\% lower across the three fractions and remains $8.760\times10^{-4}$ with 50\% of the observations. With the target representation and state-network training matched, the comparison with Basis-PINN supports the benefit of coefficient elimination for inverse recovery.

\begin{table*}[tp]
\centering
{\small
\setlength{\tabcolsep}{2pt}
\textbf{(a) Observations used: 90\%}\par
\begin{tabular}{@{}lcccc@{}}
\toprule
\appm{\textbf{Method}} & \appv{\textbf{Parabolic ($N_{\mathrm{obs}}{=}2,250$)}} & \appv{\textbf{Elliptic ($N_{\mathrm{obs}}{=}1,125$)}} & \appv{\textbf{Darcy ($N_{\mathrm{obs}}{=}230$)}} & \appv{\textbf{Fisher--KPP ($N_{\mathrm{obs}}{=}1,080$)}} \\
\midrule
\appm{Vanilla} & \appv{\res{\sci{3.421}{-2}}{\sci{9.900}{-4}}} & \appv{\res{\sci{1.264}{-2}}{\sci{7.369}{-3}}} & \appv{\res{\sci{5.399}{-3}}{\sci{1.888}{-3}}} & \appv{\res{\sci{3.164}{-3}}{\sci{3.812}{-4}}} \\
\appm{h-PINN} & \appv{\res{\sci{4.345}{-2}}{\sci{1.380}{-2}}} & \appv{\secondres{\sci{1.228}{-2}}{\sci{8.318}{-4}}} & \appv{\res{\sci{3.480}{-3}}{\sci{3.155}{-4}}} & \appv{\res{\sci{6.919}{-3}}{\sci{7.193}{-4}}} \\
\appm{Vanilla ($\lambda$)} & \appv{\res{\sci{4.495}{-3}}{\sci{1.041}{-3}}} & \appv{\res{\sci{1.316}{-2}}{\sci{1.690}{-3}}} & \appv{\res{\sci{9.802}{-4}}{\sci{2.033}{-4}}} & \appv{\res{\sci{1.048}{-2}}{\sci{1.962}{-3}}} \\
\appm{MultiAdam} & \appv{\res{\sci{1.324}{+0}}{\sci{3.132}{-1}}\,$^{\dagger}$} & \appv{\res{\sci{3.045}{-2}}{\sci{1.942}{-2}}} & \appv{\res{\sci{3.593}{-2}}{\sci{3.094}{-2}}} & \appv{\res{\sci{5.700}{-1}}{\sci{4.840}{-2}}\,$^{\dagger}$} \\
\appm{BPN} & \appv{\res{\sci{6.621}{-2}}{\sci{1.526}{-2}}} & \appv{\res{\sci{2.019}{+1}}{\sci{5.362}{+0}}\,$^{\dagger}$} & \appv{\res{\sci{2.310}{-3}}{\sci{2.944}{-4}}} & \appv{\res{\sci{2.638}{-1}}{\sci{1.909}{-1}}} \\
\appm{VarPro-F1} & \appv{\res{\sci{7.948}{-1}}{\sci{1.432}{-2}}\,$^{\dagger}$} & \appv{\res{\sci{2.081}{-2}}{\sci{2.776}{-2}}} & \appv{\res{\sci{3.342}{-1}}{\sci{5.766}{-1}}} & \appv{\res{\sci{4.043}{-1}}{\sci{6.148}{-3}}} \\
\appm{Basis-PINN} & \appv{\secondres{\sci{3.820}{-3}}{\sci{1.895}{-3}}} & \appv{\res{\sci{1.401}{-2}}{\sci{2.997}{-3}}} & \appv{\secondres{\sci{6.252}{-4}}{\sci{1.067}{-5}}} & \appv{\secondres{\sci{1.652}{-3}}{\sci{8.375}{-5}}} \\
\midrule
\appm{VP-PINN (Ours)} & \appv{\bestres{\sci{3.506}{-3}}{\sci{1.462}{-3}}} & \appv{\bestres{\sci{8.630}{-3}}{\sci{5.787}{-3}}} & \appv{\bestres{\sci{7.501}{-5}}{\sci{2.693}{-5}}} & \appv{\bestres{\sci{1.517}{-3}}{\sci{7.122}{-5}}} \\
\bottomrule
\end{tabular}\par
\vspace{4pt}
\textbf{(b) Observations used: 70\%}\par
\begin{tabular}{@{}lcccc@{}}
\toprule
\appm{\textbf{Method}} & \appv{\textbf{Parabolic ($N_{\mathrm{obs}}{=}1,750$)}} & \appv{\textbf{Elliptic ($N_{\mathrm{obs}}{=}875$)}} & \appv{\textbf{Darcy ($N_{\mathrm{obs}}{=}179$)}} & \appv{\textbf{Fisher--KPP ($N_{\mathrm{obs}}{=}840$)}} \\
\midrule
\appm{Vanilla} & \appv{\res{\sci{3.394}{-2}}{\sci{3.221}{-3}}} & \appv{\secondres{\sci{1.282}{-2}}{\sci{8.058}{-3}}} & \appv{\res{\sci{5.389}{-3}}{\sci{1.873}{-3}}} & \appv{\res{\sci{3.656}{-3}}{\sci{5.504}{-4}}} \\
\appm{h-PINN} & \appv{\res{\sci{3.708}{-2}}{\sci{2.972}{-3}}} & \appv{\res{\sci{1.288}{-2}}{\sci{4.134}{-4}}} & \appv{\res{\sci{3.518}{-3}}{\sci{2.335}{-4}}} & \appv{\res{\sci{7.176}{-3}}{\sci{1.125}{-3}}} \\
\appm{Vanilla ($\lambda$)} & \appv{\bestres{\sci{3.873}{-3}}{\sci{6.815}{-4}}} & \appv{\res{\sci{1.319}{-2}}{\sci{1.907}{-3}}} & \appv{\res{\sci{1.085}{-3}}{\sci{3.478}{-4}}} & \appv{\res{\sci{1.373}{-2}}{\sci{2.823}{-3}}} \\
\appm{MultiAdam} & \appv{\res{\sci{1.054}{+0}}{\sci{9.871}{-3}}\,$^{\dagger}$} & \appv{\res{\sci{3.454}{-2}}{\sci{7.002}{-3}}} & \appv{\res{\sci{3.595}{-2}}{\sci{3.089}{-2}}} & \appv{\res{\sci{6.355}{-1}}{\sci{1.398}{-1}}\,$^{\dagger}$} \\
\appm{BPN} & \appv{\res{\sci{5.612}{-2}}{\sci{2.125}{-2}}} & \appv{\res{\sci{1.883}{+1}}{\sci{3.356}{+0}}\,$^{\dagger}$} & \appv{\res{\sci{2.515}{-3}}{\sci{6.204}{-4}}} & \appv{\res{\sci{2.239}{-1}}{\sci{1.703}{-1}}} \\
\appm{VarPro-F1} & \appv{\res{\sci{7.953}{-1}}{\sci{1.371}{-2}}\,$^{\dagger}$} & \appv{\res{\sci{2.123}{-2}}{\sci{2.850}{-2}}} & \appv{\res{\sci{1.267}{-3}}{\sci{1.075}{-4}}} & \appv{\res{\sci{4.020}{-1}}{\sci{5.002}{-3}}} \\
\appm{Basis-PINN} & \appv{\res{\sci{4.999}{-3}}{\sci{5.150}{-4}}} & \appv{\res{\sci{1.764}{-2}}{\sci{1.804}{-3}}} & \appv{\secondres{\sci{7.558}{-4}}{\sci{7.846}{-5}}} & \appv{\secondres{\sci{1.768}{-3}}{\sci{7.613}{-5}}} \\
\midrule
\appm{VP-PINN (Ours)} & \appv{\secondres{\sci{4.245}{-3}}{\sci{1.154}{-3}}} & \appv{\bestres{\sci{1.070}{-2}}{\sci{8.065}{-3}}} & \appv{\bestres{\sci{1.785}{-4}}{\sci{1.283}{-4}}} & \appv{\bestres{\sci{1.636}{-3}}{\sci{1.175}{-4}}} \\
\bottomrule
\end{tabular}\par
\vspace{4pt}
\textbf{(c) Observations used: 50\%}\par
\begin{tabular}{@{}lcccc@{}}
\toprule
\appm{\textbf{Method}} & \appv{\textbf{Parabolic ($N_{\mathrm{obs}}{=}1,250$)}} & \appv{\textbf{Elliptic ($N_{\mathrm{obs}}{=}625$)}} & \appv{\textbf{Darcy ($N_{\mathrm{obs}}{=}128$)}} & \appv{\textbf{Fisher--KPP ($N_{\mathrm{obs}}{=}600$)}} \\
\midrule
\appm{Vanilla} & \appv{\res{\sci{3.516}{-2}}{\sci{9.047}{-3}}} & \appv{\res{\sci{1.274}{-2}}{\sci{7.750}{-3}}} & \appv{\res{\sci{5.353}{-3}}{\sci{1.608}{-3}}} & \appv{\res{\sci{4.127}{-3}}{\sci{6.011}{-4}}} \\
\appm{h-PINN} & \appv{\res{\sci{4.144}{-2}}{\sci{5.782}{-3}}} & \appv{\res{\sci{1.283}{-2}}{\sci{4.809}{-4}}} & \appv{\res{\sci{3.693}{-3}}{\sci{5.483}{-4}}} & \appv{\res{\sci{8.892}{-3}}{\sci{1.196}{-3}}} \\
\appm{Vanilla ($\lambda$)} & \appv{\res{\sci{4.786}{-3}}{\sci{9.616}{-4}}} & \appv{\res{\sci{1.311}{-2}}{\sci{1.759}{-3}}} & \appv{\res{\sci{1.220}{-3}}{\sci{4.321}{-4}}} & \appv{\res{\sci{1.559}{-2}}{\sci{2.573}{-3}}} \\
\appm{MultiAdam} & \appv{\res{\sci{1.099}{+0}}{\sci{1.263}{-1}}\,$^{\dagger}$} & \appv{\res{\sci{2.029}{-2}}{\sci{1.035}{-2}}} & \appv{\res{\sci{3.599}{-2}}{\sci{3.093}{-2}}} & \appv{\res{\sci{5.163}{-1}}{\sci{1.238}{-1}}\,$^{\dagger}$} \\
\appm{BPN} & \appv{\res{\sci{7.855}{-2}}{\sci{1.852}{-2}}} & \appv{\res{\sci{1.390}{+1}}{\sci{3.662}{+0}}\,$^{\dagger}$} & \appv{\res{\sci{2.781}{-3}}{\sci{5.513}{-4}}} & \appv{\res{\sci{1.679}{-1}}{\sci{4.419}{-2}}} \\
\appm{VarPro-F1} & \appv{\res{\sci{7.944}{-1}}{\sci{1.151}{-2}}\,$^{\dagger}$} & \appv{\res{\sci{2.011}{-2}}{\sci{2.659}{-2}}} & \appv{\res{\sci{1.283}{-3}}{\sci{8.154}{-5}}} & \appv{\res{\sci{4.029}{-1}}{\sci{4.434}{-3}}} \\
\appm{Basis-PINN} & \appv{\secondres{\sci{3.407}{-3}}{\sci{7.197}{-4}}} & \appv{\bestres{\sci{1.015}{-2}}{\sci{5.827}{-3}}} & \appv{\secondres{\sci{7.080}{-4}}{\sci{7.666}{-5}}} & \appv{\secondres{\sci{2.078}{-3}}{\sci{3.540}{-4}}} \\
\midrule
\appm{VP-PINN (Ours)} & \appv{\bestres{\sci{3.340}{-3}}{\sci{1.132}{-3}}} & \appv{\secondres{\sci{1.049}{-2}}{\sci{7.945}{-3}}} & \appv{\bestres{\sci{4.213}{-4}}{\sci{6.348}{-4}}} & \appv{\bestres{\sci{1.887}{-3}}{\sci{1.919}{-4}}} \\
\bottomrule
\end{tabular}\par
}\par
\caption{Relative $L^2$ errors in the state using 90\%, 70\%, and 50\% of the baseline observations (mean $\pm$ sample SD). Fisher--KPP uses the 7 common seeds at 1\% noise; the other problems use 3 seeds and noiseless observations. Boldface and underlining mark the lowest and second-lowest means; $\dagger$ denotes a mean error $\geq0.5$.}
\label{tab:app_observation_state}
\label{tab:app_observation_count}
\end{table*}

\begin{table*}[tp]
\centering
{\small
\setlength{\tabcolsep}{2pt}
\textbf{(a) Observations used: 90\%}\par
\begin{tabular}{@{}lcccc@{}}
\toprule
\appm{\textbf{Method}} & \appv{\textbf{Parabolic ($N_{\mathrm{obs}}{=}2,250$)}} & \appv{\textbf{Elliptic ($N_{\mathrm{obs}}{=}1,125$)}} & \appv{\textbf{Darcy ($N_{\mathrm{obs}}{=}230$)}} & \appv{\textbf{Fisher--KPP ($N_{\mathrm{obs}}{=}1,080$)}} \\
\midrule
\appm{Vanilla} & \appv{\res{\sci{2.157}{-1}}{\sci{1.991}{-2}}} & \appv{\res{\sci{3.492}{-2}}{\sci{1.640}{-2}}} & \appv{\res{\sci{3.734}{-2}}{\sci{1.207}{-2}}} & \appv{\res{\sci{3.379}{-2}}{\sci{2.686}{-3}}} \\
\appm{h-PINN} & \appv{\res{\sci{6.987}{-2}}{\sci{1.323}{-2}}} & \appv{\res{\sci{2.542}{-2}}{\sci{4.090}{-3}}} & \appv{\res{\sci{2.404}{-2}}{\sci{9.765}{-4}}} & \appv{\res{\sci{7.362}{-2}}{\sci{5.884}{-3}}} \\
\appm{Vanilla ($\lambda$)} & \appv{\res{\sci{4.521}{-2}}{\sci{1.415}{-2}}} & \appv{\secondres{\sci{2.527}{-2}}{\sci{3.429}{-3}}} & \appv{\res{\sci{8.489}{-3}}{\sci{1.486}{-3}}} & \appv{\res{\sci{1.826}{-1}}{\sci{2.221}{-2}}} \\
\appm{MultiAdam} & \appv{\res{\sci{1.000}{+0}}{\sci{1.093}{-4}}\,$^{\dagger}$} & \appv{\res{\sci{6.503}{-2}}{\sci{4.539}{-2}}} & \appv{\res{\sci{1.281}{-1}}{\sci{1.099}{-1}}} & \appv{\res{\sci{9.666}{-1}}{\sci{2.239}{-1}}\,$^{\dagger}$} \\
\appm{BPN} & \appv{\res{\sci{7.839}{-1}}{\sci{9.533}{-2}}\,$^{\dagger}$} & \appv{\res{\sci{5.763}{+0}}{\sci{5.164}{-1}}\,$^{\dagger}$} & \appv{\res{\sci{1.478}{-2}}{\sci{1.268}{-3}}} & \appv{\res{\sci{3.021}{-1}}{\sci{2.386}{-1}}} \\
\appm{VarPro-F1} & \appv{\res{\sci{8.411}{-1}}{\sci{3.042}{-2}}\,$^{\dagger}$} & \appv{\res{\sci{4.911}{-2}}{\sci{6.324}{-2}}} & \appv{\res{\sci{1.723}{+5}}{\sci{2.984}{+5}}\,$^{\dagger}$} & \appv{\res{\sci{3.685}{-1}}{\sci{2.199}{-2}}} \\
\appm{Basis-PINN} & \appv{\secondres{\sci{1.320}{-2}}{\sci{5.342}{-3}}} & \appv{\res{\sci{3.343}{-2}}{\sci{1.284}{-2}}} & \appv{\secondres{\sci{6.788}{-3}}{\sci{1.340}{-4}}} & \appv{\secondres{\sci{4.992}{-3}}{\sci{1.704}{-4}}} \\
\midrule
\appm{VP-PINN (Ours)} & \appv{\bestres{\sci{8.236}{-3}}{\sci{2.421}{-3}}} & \appv{\bestres{\sci{1.804}{-2}}{\sci{9.892}{-3}}} & \appv{\bestres{\sci{4.797}{-4}}{\sci{4.215}{-5}}} & \appv{\bestres{\sci{4.371}{-3}}{\sci{1.670}{-4}}} \\
\bottomrule
\end{tabular}\par
\vspace{4pt}
\textbf{(b) Observations used: 70\%}\par
\begin{tabular}{@{}lcccc@{}}
\toprule
\appm{\textbf{Method}} & \appv{\textbf{Parabolic ($N_{\mathrm{obs}}{=}1,750$)}} & \appv{\textbf{Elliptic ($N_{\mathrm{obs}}{=}875$)}} & \appv{\textbf{Darcy ($N_{\mathrm{obs}}{=}179$)}} & \appv{\textbf{Fisher--KPP ($N_{\mathrm{obs}}{=}840$)}} \\
\midrule
\appm{Vanilla} & \appv{\res{\sci{2.137}{-1}}{\sci{2.674}{-2}}} & \appv{\res{\sci{3.481}{-2}}{\sci{1.857}{-2}}} & \appv{\res{\sci{3.664}{-2}}{\sci{1.183}{-2}}} & \appv{\res{\sci{3.715}{-2}}{\sci{3.788}{-3}}} \\
\appm{h-PINN} & \appv{\res{\sci{6.429}{-2}}{\sci{8.760}{-3}}} & \appv{\secondres{\sci{2.495}{-2}}{\sci{4.557}{-3}}} & \appv{\res{\sci{2.405}{-2}}{\sci{9.122}{-4}}} & \appv{\res{\sci{8.365}{-2}}{\sci{1.040}{-2}}} \\
\appm{Vanilla ($\lambda$)} & \appv{\res{\sci{3.896}{-2}}{\sci{1.089}{-2}}} & \appv{\res{\sci{2.527}{-2}}{\sci{3.351}{-3}}} & \appv{\res{\sci{8.675}{-3}}{\sci{1.827}{-3}}} & \appv{\res{\sci{1.880}{-1}}{\sci{1.213}{-2}}} \\
\appm{MultiAdam} & \appv{\res{\sci{1.000}{+0}}{\sci{3.736}{-4}}\,$^{\dagger}$} & \appv{\res{\sci{1.023}{-1}}{\sci{2.590}{-2}}} & \appv{\res{\sci{1.280}{-1}}{\sci{1.098}{-1}}} & \appv{\res{\sci{9.885}{-1}}{\sci{1.366}{-1}}\,$^{\dagger}$} \\
\appm{BPN} & \appv{\res{\sci{6.248}{-1}}{\sci{1.615}{-1}}\,$^{\dagger}$} & \appv{\res{\sci{7.786}{+0}}{\sci{3.771}{+0}}\,$^{\dagger}$} & \appv{\res{\sci{1.585}{-2}}{\sci{2.940}{-3}}} & \appv{\res{\sci{2.541}{-1}}{\sci{2.010}{-1}}} \\
\appm{VarPro-F1} & \appv{\res{\sci{8.416}{-1}}{\sci{3.067}{-2}}\,$^{\dagger}$} & \appv{\res{\sci{4.970}{-2}}{\sci{6.434}{-2}}} & \appv{\res{\sci{1.049}{-2}}{\sci{8.770}{-4}}} & \appv{\res{\sci{3.647}{-1}}{\sci{1.723}{-2}}} \\
\appm{Basis-PINN} & \appv{\secondres{\sci{1.397}{-2}}{\sci{4.130}{-3}}} & \appv{\res{\sci{3.593}{-2}}{\sci{1.249}{-2}}} & \appv{\secondres{\sci{7.067}{-3}}{\sci{4.239}{-4}}} & \appv{\secondres{\sci{5.056}{-3}}{\sci{2.760}{-4}}} \\
\midrule
\appm{VP-PINN (Ours)} & \appv{\bestres{\sci{9.535}{-3}}{\sci{2.375}{-3}}} & \appv{\bestres{\sci{1.947}{-2}}{\sci{1.488}{-2}}} & \appv{\bestres{\sci{6.464}{-4}}{\sci{1.920}{-4}}} & \appv{\bestres{\sci{4.522}{-3}}{\sci{2.840}{-4}}} \\
\bottomrule
\end{tabular}\par
\vspace{4pt}
\textbf{(c) Observations used: 50\%}\par
\begin{tabular}{@{}lcccc@{}}
\toprule
\appm{\textbf{Method}} & \appv{\textbf{Parabolic ($N_{\mathrm{obs}}{=}1,250$)}} & \appv{\textbf{Elliptic ($N_{\mathrm{obs}}{=}625$)}} & \appv{\textbf{Darcy ($N_{\mathrm{obs}}{=}128$)}} & \appv{\textbf{Fisher--KPP ($N_{\mathrm{obs}}{=}600$)}} \\
\midrule
\appm{Vanilla} & \appv{\res{\sci{2.069}{-1}}{\sci{5.104}{-2}}} & \appv{\res{\sci{3.458}{-2}}{\sci{1.710}{-2}}} & \appv{\res{\sci{3.621}{-2}}{\sci{1.038}{-2}}} & \appv{\res{\sci{4.214}{-2}}{\sci{4.949}{-3}}} \\
\appm{h-PINN} & \appv{\res{\sci{5.576}{-2}}{\sci{3.734}{-3}}} & \appv{\res{\sci{2.497}{-2}}{\sci{5.460}{-3}}} & \appv{\res{\sci{2.559}{-2}}{\sci{2.329}{-3}}} & \appv{\res{\sci{9.026}{-2}}{\sci{8.124}{-3}}} \\
\appm{Vanilla ($\lambda$)} & \appv{\res{\sci{4.653}{-2}}{\sci{1.483}{-2}}} & \appv{\res{\sci{2.541}{-2}}{\sci{3.355}{-3}}} & \appv{\res{\sci{9.510}{-3}}{\sci{2.188}{-3}}} & \appv{\res{\sci{2.035}{-1}}{\sci{1.607}{-2}}} \\
\appm{MultiAdam} & \appv{\res{\sci{1.000}{+0}}{\sci{1.627}{-4}}\,$^{\dagger}$} & \appv{\res{\sci{4.007}{-2}}{\sci{1.894}{-2}}} & \appv{\res{\sci{1.282}{-1}}{\sci{1.100}{-1}}} & \appv{\res{\sci{8.344}{-1}}{\sci{2.484}{-1}}\,$^{\dagger}$} \\
\appm{BPN} & \appv{\res{\sci{1.023}{+0}}{\sci{3.110}{-1}}\,$^{\dagger}$} & \appv{\res{\sci{3.877}{+0}}{\sci{1.030}{+0}}\,$^{\dagger}$} & \appv{\res{\sci{1.684}{-2}}{\sci{2.331}{-3}}} & \appv{\res{\sci{1.839}{-1}}{\sci{3.748}{-2}}} \\
\appm{VarPro-F1} & \appv{\res{\sci{8.411}{-1}}{\sci{2.861}{-2}}\,$^{\dagger}$} & \appv{\res{\sci{4.709}{-2}}{\sci{5.992}{-2}}} & \appv{\res{\sci{1.043}{-2}}{\sci{1.032}{-3}}} & \appv{\res{\sci{3.635}{-1}}{\sci{1.563}{-2}}} \\
\appm{Basis-PINN} & \appv{\secondres{\sci{1.171}{-2}}{\sci{2.077}{-3}}} & \appv{\secondres{\sci{2.107}{-2}}{\sci{8.922}{-3}}} & \appv{\secondres{\sci{7.208}{-3}}{\sci{2.876}{-4}}} & \appv{\secondres{\sci{5.736}{-3}}{\sci{6.204}{-4}}} \\
\midrule
\appm{VP-PINN (Ours)} & \appv{\bestres{\sci{7.417}{-3}}{\sci{1.941}{-3}}} & \appv{\bestres{\sci{2.076}{-2}}{\sci{1.336}{-2}}} & \appv{\bestres{\sci{8.760}{-4}}{\sci{7.577}{-4}}} & \appv{\bestres{\sci{5.070}{-3}}{\sci{4.926}{-4}}} \\
\bottomrule
\end{tabular}\par
}\par
\caption{Relative $L^2$ errors in the target functions using 90\%, 70\%, and 50\% of the baseline observations (mean $\pm$ sample SD). Fisher--KPP uses the 7 common seeds at 1\% noise; the other problems use 3 seeds and noiseless observations. Boldface and underlining mark the lowest and second-lowest means; $\dagger$ denotes a mean error $\geq0.5$.}
\label{tab:app_observation_target}
\end{table*}


\clearpage
\section{Proofs of the Optimization Properties}
\label{app:optimization_proofs}

\subsection{Proof of Theorem~\ref{thm:vp_properties}}
\begin{proof}
Fix $\theta$ and write
\[
\mathbf Q=\mathbf A^\top\mathbf W\mathbf A+\alpha\mathbf I_q,
\qquad
\mathbf b=\mathbf A^\top\mathbf W\mathbf d.
\]
We omit the dependence on $\theta$. Since $\mathbf Q\succ0$, the
coefficient minimizer is unique and satisfies
\begin{equation}
\mathbf Q\mathbf c^\star=\mathbf b.
\label{eq:app_normal_equation}
\end{equation}

\paragraph{Proof of (i).}
Let $\mathbf e=\mathbf c-\mathbf c^\star$. Expanding the quadratic terms in
\eqref{eq:joint_objective} gives
\begin{align*}
\mathcal J(\theta,\mathbf c)
-\overline{\mathcal J}(\theta)
={}&\frac12\mathbf e^\top\mathbf Q\mathbf e
+\mathbf e^\top(\mathbf Q\mathbf c^\star-\mathbf b)\\
={}&\frac12\mathbf e^\top\mathbf Q\mathbf e,
\end{align*}
where the second equality follows from
\eqref{eq:app_normal_equation}. This proves \eqref{eq:gap_identity}.
Positive definiteness implies that the gap is nonnegative and vanishes
if and only if $\mathbf c=\mathbf c^\star(\theta)$.

\paragraph{Proof of (ii).}
Part (i) gives
\[
\min_{\mathbf c}\mathcal J(\theta,\mathbf c)
=\overline{\mathcal J}(\theta)
\]
for every $\theta$. Taking the infimum over $\theta$ therefore yields
\[
\inf_{\theta,\mathbf c}\mathcal J(\theta,\mathbf c)
=\inf_\theta\overline{\mathcal J}(\theta).
\]
If $\theta^\star$ is a global minimizer of the reduced objective, then
for every $(\theta,\mathbf c)$,
\[
\mathcal J\bigl(\theta^\star,\mathbf c^\star(\theta^\star)\bigr)
=\overline{\mathcal J}(\theta^\star)
\leq\overline{\mathcal J}(\theta)
\leq\mathcal J(\theta,\mathbf c).
\]
Thus the corresponding pair is a global minimizer of the joint
objective. Conversely, any global minimizer
$(\theta^\star,\widehat{\mathbf c})$ of the joint objective must satisfy
$\widehat{\mathbf c}=\mathbf c^\star(\theta^\star)$ by part (i).
The equality of the infima then implies that $\theta^\star$ minimizes
the reduced objective.

\paragraph{Proof of (iii).}
The coefficient objective is quadratic in $\mathbf c$ and continuously
differentiable in $\theta$. Its polynomial coefficients
$\mathbf Q(\theta)$ and $\mathbf b(\theta)$ are therefore continuously
differentiable; they can be recovered from finite linear combinations
of objective values at fixed coefficient vectors. Since
$\mathbf Q(\theta)\succ0$, the solution
$\mathbf c^\star(\theta)=\mathbf Q(\theta)^{-1}\mathbf b(\theta)$ is
continuously differentiable locally. The chain rule gives
\begin{align}
\nabla_\theta\overline{\mathcal J}(\theta)
={}&\partial_\theta\mathcal J
\bigl(\theta,\mathbf c^\star(\theta)\bigr)\nonumber\\
&+\left[\frac{\partial\mathbf c^\star(\theta)}{\partial\theta}\right]^\top
\nabla_{\mathbf c}\mathcal J
\bigl(\theta,\mathbf c^\star(\theta)\bigr).
\label{eq:app_chain_rule}
\end{align}
The last factor is
\[
\nabla_{\mathbf c}\mathcal J
\bigl(\theta,\mathbf c^\star(\theta)\bigr)
=\mathbf Q(\theta)\mathbf c^\star(\theta)-\mathbf b(\theta)
=\mathbf0.
\]
The second term in \eqref{eq:app_chain_rule} therefore vanishes,
giving \eqref{eq:exact_profile_gradient}. Since the coefficient
gradient is zero at $\mathbf c^\star(\theta)$ for every $\theta$,
the reduced gradient vanishes if and only if both partial gradients
of the joint objective vanish at
$(\theta,\mathbf c^\star(\theta))$. In evaluating
$\partial_\theta\mathcal J$, the coefficients are held fixed, while
the dependence of $\mathbf A(\theta)$ and $\mathbf d(\theta)$ on
the state network is retained.

\end{proof}

\paragraph{Nonnegative coefficients.}
For \eqref{eq:nnls}, let $\mathbf c^\star$ denote the constrained
minimizer and set $\mathbf g^\star=\mathbf Q\mathbf c^\star-\mathbf b$.
For any feasible $\mathbf c\geq\mathbf0$, the same expansion gives
\[
\mathcal J(\theta,\mathbf c)-\overline{\mathcal J}(\theta)
=(\mathbf g^\star)^\top(\mathbf c-\mathbf c^\star)
+\frac12\|\mathbf c-\mathbf c^\star\|_{\mathbf Q}^2.
\]
The KKT conditions \eqref{eq:nnls_kkt} imply
$(\mathbf g^\star)^\top(\mathbf c-\mathbf c^\star)
=(\mathbf g^\star)^\top\mathbf c\geq0$.
The gap is nonnegative, which gives the conditional-minimum property
and the equivalence of global minimizers on $\mathbb R_+^q$.
The additional linear term need not vanish, so the unconstrained
identity \eqref{eq:gap_identity} does not extend unchanged to NNLS.

Under the positive-definiteness assumption of
Theorem~\ref{thm:vp_properties}, the constrained minimizer is unique.
Continuity of $\mathbf Q$ gives local uniform positive definiteness,
so the minimizers are locally bounded. Since the feasible set
$\mathbb R_+^q$ is fixed, Danskin's theorem~\cite{danskin1967theory}
then gives \eqref{eq:exact_profile_gradient}, including at changes
of the active set. This argument does not require differentiating
the constrained solution map. A stationary point of the reduced
objective corresponds to a joint constrained stationary point:
the state gradient vanishes and the coefficients satisfy
\eqref{eq:nnls_kkt}. The unconstrained condition
$\nabla_{\mathbf c}\mathcal J=\mathbf0$ is not required at an active
constraint.

\end{document}